\documentclass{article} 
\usepackage{iclr2027_conference,times}

\usepackage{amsmath,amsfonts,bm}

\def\eqref#1{equation~\ref{#1}}

\def\1{\bm{1}}

\DeclareMathAlphabet{\mathsfit}{\encodingdefault}{\sfdefault}{m}{sl}
\SetMathAlphabet{\mathsfit}{bold}{\encodingdefault}{\sfdefault}{bx}{n}

\usepackage{hyperref}
\usepackage{url}
\usepackage{graphicx}
\usepackage{booktabs}
\usepackage{subcaption}
\usepackage{xcolor}
\usepackage[table]{xcolor}
\usepackage{tcolorbox}
\usepackage{multirow}

\title{Vision-Language-Action Models are \\ Inherent Verifiers: Test-Time Scaling \\ via Likelihood-Based Visual Prompting}

\author{%
{\bfseries
Donghwan Kim$^1$ \quad
Taewook Kang$^2$ \quad
Hyeonbeom Choi$^2$
}\\[0.2em]
{\bfseries
Jonghyun Choi$^2$
\quad Tae-Kyun Kim$^1$\thanks{Tae-Kyun Kim is a corresponding author.}
}\\[0.4em]
$^1$KAIST \quad
$^2$Seoul National University\\[0.4em]
\texttt{\{donghwan.kim, kimtaekyun\}@kaist.ac.kr} \\[0.2em]
\texttt{\{tw.kang, gusqja1228, jonghyunchoi\}@snu.ac.kr}\\[0.2em]
}

\iclrfinalcopy 
\begin{document}

\maketitle
\pagestyle{fancy}
\fancyhf{}

\fancyhead[L]{\small Preprint}
\fancyfoot[C]{\thepage}

\renewcommand{\headrulewidth}{0.4pt}
\setlength{\headheight}{14pt}

\thispagestyle{fancy}

\begin{abstract}
Test-time scaling (TTS) has recently emerged as a powerful paradigm for improving Vision-Language-Action (VLA) models without requiring expensive fine-tuning.
However, existing TTS approaches typically rely on training external verifiers or are strictly limited to autoregressive action decoders.
To address these limitations, we introduce \underline{\textbf{L}}ikelihood-Based \underline{\textbf{V}}isual \underline{\textbf{P}}rompting (\textbf{LVP}), a training-free, verifier-free test-time scaling framework and reveal that generalist VLA policies can serve as their own inherent verifiers.
LVP first projects action candidates directly into the 2D image space via perspective-aware action projection, overlaying future trajectory and gripper poses as structured visual prompts.
We then reframe action verification as an evaluative Visual Question Answering (VQA) task.
By prompting the VLA to evaluate the quality of the visually prompted action via a multiple-choice question (e.g., grading the action from ``Poor'' to ``Excellent''), we leverage the model's internal conditional token likelihoods to compute an expected action quality score for candidate ranking.
Furthermore, we introduce an attention-guided token pruning mechanism to alleviate the computational overhead of processing multi-sample visual prompts.
By leveraging the visual attention maps generated during the action proposal stage, LVP dynamically discards task-irrelevant visual tokens during the verification phase.
In the experiments, LVP improves autoregressive and diffusion/flow-matching based VLA models across diverse simulation and real-world benchmarks.
\end{abstract}
\section{Introduction}
\label{sec1:intro}

Vision-Language-Action (VLA) models~\citep{rt1_2022, rt2_2023, octo_2024, openvla_2024, pi0_2024, gr00tn1_2025, geminirobotics_2025, pi05_2025, geminirobotics15_2025} have recently emerged as a promising paradigm for general-purpose robotic manipulation, leveraging large-scale vision-language pretraining~\citep{palix_2023, palme_2023, prismatic_2024, paligemma_2024, vila_2024, eagle2_2025, gemini25_2025} and supervised fine-tuning (SFT) on action-labeled robot data~\citep{open_x_embodiment_2024, bridgedata_2023, droid_2024} to enable instruction-conditioned control across diverse tasks.
Despite their impressive performance, pretrained VLA policies often exhibit brittle behaviors when deployed in long-horizon or distribution-shifted scenarios.
To overcome these generalization bottlenecks without the prohibitive computational cost of model retraining, recent works~\citep{vgps_2024, robomonkey_2025, taco_2025, mgselect_2026} have explored \textbf{test-time scaling (TTS)} strategies.
These methods improve performance at inference time by sampling multiple action candidates and selecting the optimal trajectory using auxiliary evaluation signals.

However, existing TTS methods for VLA models largely suffer from additional training overheads or restrictive architectural dependencies.
Specifically, prior works use repeated sampling and Best-of-N selection~\citep{scaling_2023} with a specialized value function~\citep{vgps_2024}, an external VLM-based action verifier~\citep{robomonkey_2025}, or an auxiliary coin-flipping network~\citep{taco_2025}.
Although effective, these methods require training auxiliary networks, which degrades generalizability on domain shift beyond the verifier's training distribution~\citep{prm_2025, mgselect_2026}.
In contrast, recent verifier-free alternatives attempt to estimate model uncertainty directly.
For instance, MG-Select~\citep{mgselect_2026} computes self-uncertainty via a condition-masking reference distribution, yet it still requires fine-tuning the base VLA policy.
SCALE~\citep{scale_2026} achieves a training-free setup by modulating visual attention and action decoding via token-level self-uncertainty.
However, MG-Select and SCALE are strictly restricted to autoregressive action decoders, because the uncertainty estimation is conducted on the categorical distribution.
Consequently, they cannot support modern diffusion/flow-matching based VLA policies, significantly limiting their general applicability.

We approach this problem from a fundamentally different perspective and ask: \textit{Can a pretrained VLA model evaluate its own action candidates without additional training or external verifiers?}
Our key observation is that action evaluation does not need to occur in the raw robotic action space.
Instead, action candidates can be projected directly into the image space by visualizing predicted translations and rotations as spatial overlays directly on the robot's camera observation.
Compared to action space trained with action-labeled robotics dataset, image space is highly pre-trained with large-scale vision-language dataset.
Once rendered as structured visual prompts, action evaluation is reframed as a multi-modal visual reasoning task.
Specifically, we formulate action assessment as an evaluative Visual Question Answering (VQA) problem using a multiple-choice question (MCQ) format (e.g., choosing among ``Poor'', ``Fair'', ``Good'', or ``Excellent'') and measure the conditional token likelihood of each option under the base VLA.
The expected score derived from these token probabilities serves as an implicit reward, enabling a principled selection of the optimal action among the sampled candidates.

Based on this insight, we propose \textbf{Likelihood-Based Visual Prompting (LVP)}, a training-free, verifier-free test-time scaling framework for VLA models.
LVP operates in three stages:
\textit{(1) Action generation,} sampling multiple action candidates from the base policy,
\textit{(2) Action projection,} projecting each action candidate into the 2D workspace image as structured visual prompts that visually represent future translation paths and gripper rotations, and 
\textit{(3) Action verification,} computing the conditional token likelihoods of the quality descriptors to rank and select the best candidate.
Crucially, LVP requires \textbf{no fine-tuning} and \textbf{no additional verifiers}, leveraging only the inherent vision-language pretraining and conditional likelihood estimation capabilities of the frozen VLA policy.
To further address the computational bottleneck of evaluating multiple visual prompts, we introduce an attention-guided token pruning mechanism.
By utilizing the attention weights generated during the action proposal stage, LVP dynamically discards task-irrelevant visual tokens during the verification phase.
Consequently, LVP provides a unified, efficient test-time scaling framework that is natively compatible with both autoregressive and diffusion/flow-matching based VLA policies.

We validate Likelihood-Based Visual Prompting (LVP) on simulated and real-world benchmarks across diverse autoregressive and diffusion/flow-matching based VLA models.
Our extensive evaluations demonstrate that LVP consistently yields significant performance gains on diverse state-of-the-art (SOTA) VLAs across diverse environments.
In particular, LVP improves task success rates by up to $\boldsymbol{+17.3\%}$ in Simpler-Fractal environments and $\boldsymbol{+10.3\%}$ under severe OOD layout perturbations, outperforming existing test-time scaling baselines.
In real-world experiments, LVP achieves an $\boldsymbol{18.8\%}$ improvement in in-distribution environments and $\boldsymbol{15.6\%}$/$\boldsymbol{11.4\%}$ improvements under layout/camera perturbations.
Additionally, we show that our attention-guided token pruning strategy decreases verification latency by over $\boldsymbol{2.3\times}$ for $16$ samples with negligible loss in performance, enabling efficient closed-loop deployment.

\vspace{-5pt}
\section{Related Work}
\label{sec2:related_work}

\paragraph{Test-time scaling on Vision-Language-Action models.}
Test-time scaling (TTS) has emerged as a key paradigm to improve the inference-time reasoning and generalization of Vision-Language-Action (VLA) models without parameter retraining.
Several methods train the auxiliary verifier to re-rank sampled actions.
V-GPS~\citep{vgps_2024} trains external value functions, RoboMonkey~\citep{robomonkey_2025} fine-tunes a VLM-based action verifier, and TACO~\citep{taco_2025} trains a coin-flipping classifier.
These verifier-based methods require additional training for verifiers and struggle on generalization to unseen environments~\citep{prm_2025, mgselect_2026}.
On the other hand, verifier-free methods such as MG-Select~\citep{mgselect_2026} and SCALE~\citep{scale_2026} leverage self-uncertainty to re-rank sampled actions or modulate visual attention and action sampling.
However, these are fundamentally incompatible with diffusion or flow-matching policies.

\paragraph{Visual prompting in VLM and VLA.}
Visual prompting modifies input images with explicit visual markers to improve spatial grounding and visual reasoning in Vision-Language Model (VLM).
In general computer vision, methods such as Set-of-Marks~\citep{setofmark_2023}, \citet{redcircle_2023}, and FGVP~\citep{fgvp_2023} overlay bounding boxes, segmentation masks, or colored circles to steer VLM focus on specific target objects.
In robotic manipulation, visual overlays have been integrated into both forward generation and candidate evaluation.
TraceVLA~\citep{tracevla_2025} extracts historical end-effector motion trajectories using tracking models to enhance spatio-temporal awareness.
MolmoAct~\citep{molmoact_2026} and ThinkAct~\citep{thinkact_2025} predict 2D spatial trajectory points as intermediate visual plans before feeding them into action execution modules.
While PIVOT~\citep{pivot_2024} renders candidate visual representations onto images to evaluate robot actions using VLM evaluator, LVP unifies both candidate generation and verification within a single VLA model.

\vspace{-3pt}
\paragraph{VLM/LLM-based reward functions.}
Using foundation language and multimodal models as automated reward evaluators has been widely adapted across reinforcement learning and robotics.
These evaluators can be categorized into black-box, white-box, and likelihood-based frameworks.
\textit{Black-box evaluators}, such as DRESS~\citep{dress_2025} and 3DPhysVideo~\citep{3dphysvideo_2026}, prompt proprietary LLMs or VLMs to generate natural language critique or scalar numerical scores.
\textit{White-box evaluators}, including LLaVA-reward~\citep{llava-reward_2025} and RoboMonkey~\citep{robomonkey_2025}, fine-tune specialized reward heads on human preference or trajectory datasets.
More recently, \textit{likelihood-based reward modeling} has gained popularity in NLP and multimodal ranking: \cite{beyond_2024} and ASRank~\citep{asrank_2025} convert categorical token log-probabilities into continuous ranking scores, while LLM-as-a-Verifier~\citep{llm-as-a-verifier_2026} formalizes token likelihood verification for text and image data.
LVP extends likelihood-based reward modeling directly to physical robotic control.
By formulating action evaluation as an evaluative VQA task, LVP derives implicit rewards from conditional token likelihoods.

\vspace{-3pt}
\paragraph{Visual token pruning.}
Processing high-resolution vision inputs in VLMs and video foundation models introduces significant computational latency, as sequence self-attention scales quadratically with the number of visual tokens.
Recent works show that visual token representations contain substantial spatial and temporal redundancy.
FastV~\citep{fastv_2024} prunes visual tokens with low-attention in early transformer layers, while SparseVLM~\citep{sparsevlm_2025} uses text-guided attention maps to sparsify vision features.
In robotics, VLA-Cache~\citep{vla-cache_2025} adaptively caches and reuses static background visual tokens across frames.
While existing VLA token pruning techniques focus exclusively on accelerating the action generation pass, LVP introduces a pruning mechanism for the verification phase.
By aggregating self-attention weights from the action proposal pass, LVP can prune visual tokens effectively without performance degradation.

\begin{figure}
\centering
\includegraphics[width=1.0\linewidth]{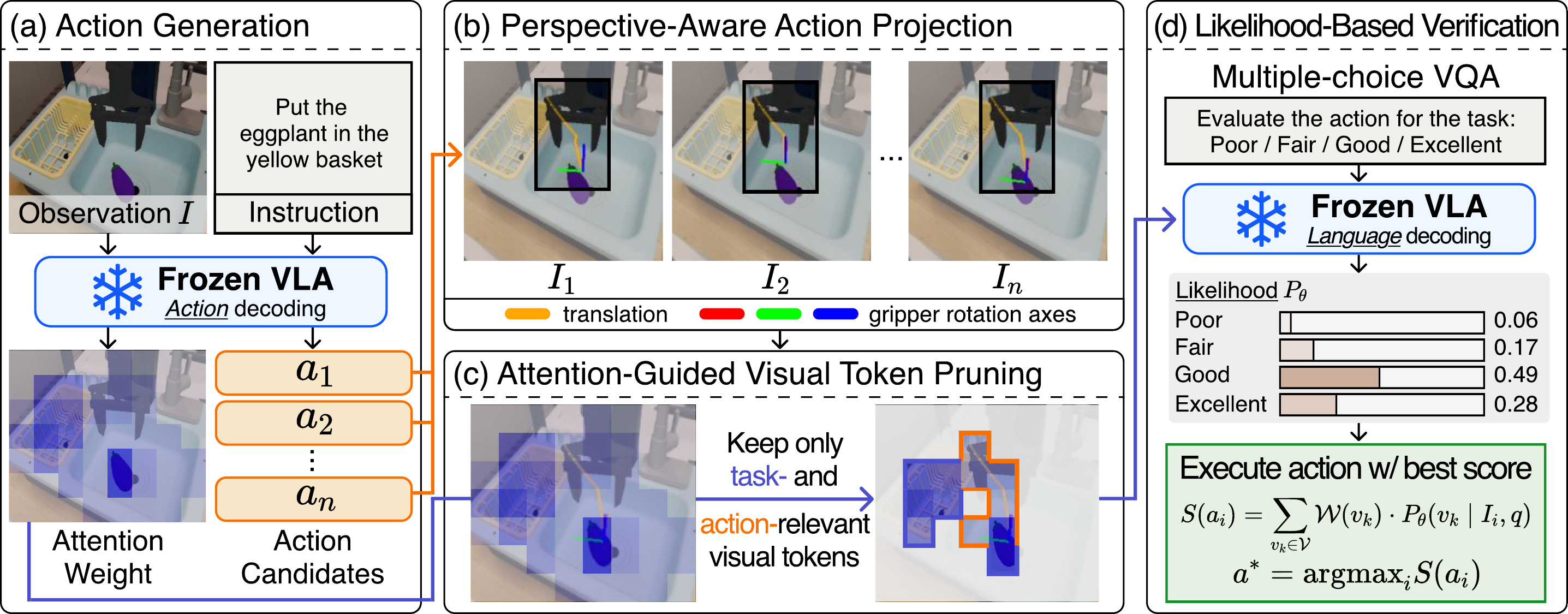}
\caption{
Overview of LVP.
\textbf{(a)} We sample $N$ candidates using the pre-trained VLA models with action decoding.
\textbf{(b)} The sampled action candidates are projected into the 2D image space via \textbf{perspective-aware action projection} (Sec.~\ref{subsec3.2:projection}).
We visualize the corresponding translation and target gripper's orientation with orange and RGB lines, respectively.
\textbf{(c)} Based on the visual attention weights in the (a) generation stage, \textbf{attention-guided visual token pruning} mechanism discards task-irrelevant visual tokens (Sec.~\ref{subsec3.4:pruning}).
\textbf{(d)} Given the visually prompted images with token pruning, we rank the action candidates via \textbf{token likelihood-based verification} (Sec.~\ref{subsec3.3:likelihood}).
We query multiple-choice question to the pre-trained VLA models with language decoding, acquire the conditional token likelihoods, and transform into the final score.
}
\label{fig:overview}
\end{figure}

\section{Likelihood-Based Visual Prompting}
\label{sec3:method}

We introduce \textbf{Likelihood-Based Visual Prompting (LVP)}, a training-free, verifier-free and decoder-agnostic test-time scaling framework that exploits the inherent self-verification capabilities of generalist Vision-Language-Action (VLA) models.
The core insight of LVP is that action verification does not need to rely on separate value functions or reward functions.
Instead, we leverage camera projection to map physical action candidates back into the 2D visual-semantic space in which the underlying foundation Vision-Language Model (VLM) was pre-trained.
By translating action verification into an evaluative Visual Question Answering (VQA) task, the frozen VLA itself can serve as a zero-shot reward model.

\subsection{Overview}
\label{subsec3.1:overview}

Let $I \in \mathcal{I}$ denote the RGB camera observation, and let $g$ be the natural language task instruction.
A generalist VLA policy parametrized by $\theta$ is formulated as a conditional probability distribution $\pi_\theta(a \mid I, g)$ over the action space $\mathcal{A}$.
To enhance the policy's performance and robustness at test-time, LVP implements an inference-time scaling pipeline consisting of three sequential stages:

\textbf{Stage 1: Multi-sample action proposal.}
Given the current observation $I$ and task instruction $g$, we sample $N$ candidates from the learned distribution:
\begin{equation}
    \{a_i\}_{i=1}^N \sim \pi_\theta(\cdot \mid I, g).
\end{equation}

\textbf{Stage 2: Perspective-aware action projection.}
To make the 3D actions $\{a_i\}$ legible to the visual-reasoning capabilities of the VLM, we project the action parameters directly onto the 2D image.
For each candidate $a_i$, we overlay its translation and the target gripper's orientation (Sec.~\ref{subsec3.2:projection}):
\begin{equation}
    \{I_i\}_{i=1}^N = \Pi(\{a_i\}_{i=1}^N, I),
\end{equation}
where $I_i$ represents the visually prompted observations and $\Pi$ represents the projection function.

\textbf{Stage 3: Token likelihood-based verification.}
For each visually prompted image $I_i$, we query the frozen model $\pi_\theta$ with its language-modeling head (Sec.~\ref{subsec3.3:likelihood}).
We prompt the model with an evaluative multiple-choice question $q(g)$.
The final score $\mathcal{S}(a_i)$ for each candidate is the expected utility computed over the normalized conditional token log-likelihoods of the designated ordinal options.
Finally, the candidate maximizing this implicit zero-shot reward is executed:
\begin{equation}
    a^* = \arg\max_{a_i} \mathcal{S}(a_i).
\end{equation}

\subsection{Perspective-Aware Action Projection}
\label{subsec3.2:projection}

To translate 3D robotic actions into spatial signals legible to the pre-trained VLA model, we project action candidates directly onto the 2D observation $I$.
Given an action candidate $a_i = [\Delta x, \Delta y, \Delta z, \Delta \phi, \Delta \theta, \Delta \psi, s^{\text{grip}}]^T \in \mathcal{A}$ containing 6-DoF end-effector deltas and gripper states, we integrate these local controls through the robot's kinematic chain to compute future 3D poses.

To map these 3D poses onto the image plane, we apply a perspective camera projection pipeline transforming coordinates across frames:
\begin{equation}
    \text{Robot Frame } \mathcal{F}_{\text{robot}} \;\stackrel{\mathbf{T}_{\text{camera}}^{\text{robot}}}{\longrightarrow}\; \text{Camera Frame } \mathcal{F}_{\text{camera}} \;\stackrel{\mathbf{K}}{\longrightarrow}\; \text{2D Image Plane } \mathcal{U}.
\end{equation}
For each candidate $a_i$, we render its translational path as a sequence of connected orange lines and project the target end-effector orientation as a localized tri-axial RGB coordinate frame (X=red, Y=green, Z=blue).
This perspective-aware rendering yields $N$ visually prompted observations:
\begin{equation}
    \{I_i\}_{i=1}^N = \Pi(\{a_i\}_{i=1}^N, I),
\end{equation}
where $\Pi$ denotes the complete 3D-to-2D projection and rendering function.
By converting low-dimensional kinematics into visual pixel-space overlays, we exploit the dense spatial-semantic grounding of the underlying VLM.
See Appendix~\ref{secA:projection} for details.

\subsection{Token Likelihood-Based Verification}
\label{subsec3.3:likelihood}
Once action candidates are projected into the image as visual prompts, LVP transforms action evaluation from a regression problem in unseen parameter space into an evaluative \textbf{Visual Question Answering (VQA)} task in visual-semantic space.
Rather than relying on auxiliary networks, LVP utilizes the frozen VLA's language decoder to perform zero-shot qualitative assessment.
Given the visually prompted image $I_i$ and question $q(g)$, which is constructed with the task instruction $g$, information of visual overlays, and multiple choices $\mathcal{V}$, we acquire the raw next-token logits and apply a localized softmax over the set $\mathcal{V}$ to obtain a normalized conditional probability distribution:
\begin{equation}
    P_{\theta}(v_k \mid I_i, q) = \frac{\exp\left(\text{logits}(v = v_k \mid I_i, q)\right)}{\sum_{v_j \in \mathcal{V}} \exp\left(\text{logits}(v = v_j \mid I_i, q)\right)}.
\label{eq:localized_softmax}
\end{equation}
To rank the action candidates, we convert this discrete categorical distribution into a continuous scalar reward.
We define a utility mapping $\mathcal{W}: \mathcal{V} \to \mathbb{R}$, which assigns a reward for each quality option.
The continuous implicit reward score $\mathcal{S}(a_i)$ is formulated as the expected utility over the localized probability space:
\begin{equation}
    S(a_i) = \sum_{v_k \in \mathcal{V}} \mathcal{W}(v_k) \cdot P_{\theta} (v_k \mid I_i, q).
\label{eq:expected_utility}
\end{equation}
The action candidate $a^*=\arg\max_{a_i} S(a_i)$ is selected for execution.
See Appendix~\ref{sec:verification} for details.

\subsection{Attention-Guided Visual Token Pruning}
\label{subsec3.4:pruning}

To eliminate the computational latency of evaluating batches of visually prompted candidate observations, we introduce a training-free visual token pruning strategy.
We observe that background visual tokens spatially unrelated to the manipulation task can be safely discarded without degrading verification accuracy.
LVP reuses the self-attention weights recorded during the initial action generation pass to extract task-relevant spatial saliency maps.

For a sequence of visual tokens $\mathbf{X}_{\text{vis}} = \{x_j^v\}_{j=1}^M$, we compute a task-attention saliency mask $\mathbf{A}$ by aggregating action-to-vision attention weights across the decoder layers $\mathcal{L}$.
This mask identifies the top-$M'$ tokens focused on the robot and workspace objects:
\begin{equation}
    \mathbf{X}_{\text{vis}}^{\text{attn}} = \text{Top-}M'(\{x_j^v\}_{j=1}^M, \mathbf{A}), \quad \text{where } M' \ll M.
\end{equation}
Because visual prompts are rendered \textit{after} action generation, an attention-only mask risks discarding the visual overlays.
To preserve these prompt cues, we compute a secondary spatial mask $\mathbf{X}_{\text{vis}}^{\text{prompt}}$ using the $\ell_2$-norm difference between visually prompted and unprompted token embeddings:
\begin{equation}
    \mathbf{X}_{\text{vis}}^{\text{prompt}} = \text{Top-}M'\left(\{x_j^v\}_{j=1}^M, \|\mathbf{X}_{\text{vis}} - \mathbf{X}_{\text{vis}}^{\text{original}}\|_2\right).
\end{equation}
The final sparsified token set passed to the VLA evaluator is formed by the union of both pathways: $\mathbf{X}_{\text{vis}}^{\text{pruned}} = \mathbf{X}_{\text{vis}}^{\text{attn}} \cup \mathbf{X}_{\text{vis}}^{\text{prompt}}.$    
See Appendix~\ref{sec:detailed_pruning} for details.

\section{Experiments}
\label{sec4:experiments}
\vspace{-3pt}
To evaluate the effectiveness, generality, and computational efficiency of Likelihood-Based Visual Prompting (LVP), we perform simulated and real-world robotic manipulation experiments.
We structure our empirical evaluation to answer the following research questions:
(1) Does LVP consistently improve the task success rates of diverse generalist VLA backbones, including autoregressive and flow-matching policies?
(2) Does LVP exhibit superior robustness under severe out-of-distribution environmental shifts?
(3) Can our attention-guided token pruning strategy mitigate the computational latency of multi-sample verification to support closed-loop real-world control?

\vspace{-3pt}
\subsection{Simulation Experiments}
\label{subsec4.2:simulation}
\vspace{-3pt}
In this section, we conduct extensive simulation experiments to evaluate our proposed LVP framework.
These evaluations are structured across different VLA backbones and environments to validate LVP's effectiveness, model-agnostic nature, and robustness under perturbations.
We compare more diverse test-time scaling baselines using OpenVLA~\citep{openvla_2024} backbone on LIBERO~\citep{libero_2023} benchmark in Appendix~\ref{sec:openvla}, while we mainly use SOTA VLA models in the main paper.
See Appendix~\ref{sec:backbones} and Appendix~\ref{sec:baselines} for details of backbones and baselines.

\begin{table}[t]
\caption{
Success rate comparisons (\%) on the SimplerEnv (Google Robot) using the MolmoAct backbone. 
We report success rate of LVP using a full token budget ($M=392$) and our pruned token budget ($M'=28$) using the zero-shot and fine-tuned base policies.
A dagger (\textdagger) denotes results obtained following author's implementation.
\vspace{-5pt}
}
\label{tab3:molmoact}
\begin{center}
\resizebox{0.9\linewidth}{!}{
\begin{tabular}{lllll}
\toprule
& \multicolumn{3}{c}{Tasks (Success Rate, \%)} & \\
\cmidrule(lr){2-4}
Method & Pick coke can & Move near & Open/Close drawer & Average \\
\midrule
MolmoAct (Zero-shot) & 71.3 & 73.8 & 66.5 & 70.5 \\
+ SCALE\textdagger & 81.0 (+9.7) & \textbf{77.8 (+4.0)} & \underline{75.5 (+9.0)} & \underline{78.1 (+7.6)} \\
+ LVP (w/ Molmo-7B VLM) & \underline{81.7 (+10.4)} & 72.2 (-1.6) & 73.1 (+6.6) & 75.7 (+5.2) \\
\textbf{+ LVP (Full tokens)} & \textbf{82.7 (+11.4)} & \underline{75.9 (+2.1)} & \textbf{78.7 (+12.2)} & \textbf{79.1 (+8.6)} \\
\textbf{+ LVP (Pruned)} & \textbf{82.7 (+11.4)} & 70.4 (-3.4) & 75.0 (+8.5) & 76.0 (+5.5) \\
\midrule
MolmoAct (Fine-tuned) & 77.7 & 77.1 & 60.0 & 71.6 \\
+ SCALE\textdagger & 87.7 (+10.0) & 76.9 (-0.2) & 70.4 (+10.4) & 78.3 (+6.7) \\
+ LVP (w/ Molmo-7B VLM) & \underline{89.0 (+11.3)} & \textbf{80.6 (+3.5)} & 73.1 (+13.1) & \underline{80.9 (+9.3)} \\
\textbf{+ LVP (Full tokens)} & 87.0 (+9.3) & \underline{77.8 (+0.7)} & \underline{76.4 (+16.4)} & 80.4 (+8.8) \\
\textbf{+ LVP (Pruned)} & \textbf{91.3 (+13.6)} & 75.9 (-1.2) & \textbf{77.3 (+17.3)} & \textbf{81.5 (+9.9)} \\
\bottomrule
\vspace{-20pt}
\end{tabular}
}
\end{center}
\end{table}
\vspace{-5pt}
\paragraph{SimplerEnv benchmark.}
We evaluate LVP on the SimplerEnv benchmark~\citep{simpler_2024} across WidowX and Google Robot platforms.
In Tab.~\ref{tab3:molmoact}, we evaluate the performance of LVP on the SimplerEnv (Google Robot) using the autoregressive MolmoAct~\citep{molmoact_2026} backbone under two training conditions: zero-shot and fine-tuned on the RT-1~\citep{rt1_2022} dataset.
We compare LVP against SCALE~\citep{scale_2026} and the base policy across three representative tasks: \textit{Pick coke can}, \textit{Move near}, and \textit{Open/Close drawer}.
For zero-shot MolmoAct, LVP with full tokens achieves a $+8.6\%$ average improvement over the base policy, outperforming SCALE by $+1.0\%$.
Under the fine-tuned setup, LVP with token pruning achieves the best overall performance ($81.5\%$) with $\mathbf{+9.9\%}$ \textbf{average increase} over the base policy.
Most notably, on the highly geometric \textit{Open/Close drawer} task, LVP improves the success rate by a remarkable \textbf{$+17.3\%$} ($60.0\% \to 77.3\%$).
This indicates that our proposed perspective-aware action projection (Sec.~\ref{subsec3.2:projection}) directly clarifies spatial trajectory, improving spatial reasoning capability.

\begin{table}[t]
\centering
\caption{
We report success rate of LVP using a full token budget ($M=64$) and our pruned token budget ($M'=8$) using GR00T N1.7 backbone.
An asterisk (*) denotes results reproduced by utilizing officially released checkpoints.
}
\label{tab3:groot}
\begin{subtable}{\linewidth}
\centering
\caption{
Success rate comparisons (\%) on SimplerEnv (WidowX).
A dagger (\textdagger) denotes results obtained following author's implementation.
}
\label{tab4:groot-bridge}
\resizebox{\linewidth}{!}{
\begin{tabular}{llllll}
\toprule
& \multicolumn{4}{c}{Tasks (Success Rate, \%)} & \\
\cmidrule(lr){2-5}
Method & Spoon & Carrot & Eggplant & Cube & Average \\
\midrule
GR00T N1.7* & 80.0 & 65.0 & 39.5 & 35.5 & 55.0 \\
+ RoboMonkey\textdagger & 56.0 (-24.0) & 29.0 (-36.0) & \underline{54.0 (+14.5)} & \textbf{40.0 (+4.5)} & 44.8 (-10.2) \\
\textbf{+ LVP (Full tokens)} & \underline{81.0 (+1.0)} & \textbf{68.0 (+3.0)} & \textbf{54.5 (+15.0)} & 36.5 (+1.0) & \textbf{60.0 (+5.0)} \\
\textbf{+ LVP (Pruned)}    & \textbf{83.0 (+3.0)} & \underline{66.0 (+1.0)} & 47.5 (+8.0) & \underline{37.0 (+1.5)} & \underline{58.4 (+3.4)} \\
\bottomrule
\end{tabular}
}
\end{subtable}
\vspace{0.5pt}

\begin{subtable}{\linewidth}
\centering
\caption{
Success rate comparisons (\%) on SimplerEnv (Google Robot).
}
\label{tab5:groot-fractal}
\resizebox{\linewidth}{!}{
\begin{tabular}{lllll}
\toprule
& \multicolumn{3}{c}{Tasks (Success Rate, \%)} & \\
\cmidrule(lr){2-4}
Method & Open drawer & Close drawer & Place in closed drawer & Average \\
\midrule
GR00T N1.7* & 41.0 & 51.0 & \underline{15.0} & 35.7 \\
\textbf{+ LVP (Full tokens)} & \textbf{50.0 (+9.0)} & \textbf{60.5 (+9.5)} & \underline{15.0 (+0.0)} & \textbf{41.8 (+6.1)} \\
\textbf{+ LVP (Pruned)}    & \underline{45.0 (+4.0)} & \underline{60.0 (+9.0)} & \textbf{19.0 (+4.0)} & \underline{41.3 (+5.6)} \\
\bottomrule
\end{tabular}
}
\end{subtable}
\vspace{-5pt}
\end{table}
Additionally, we validate that LVP is decoder-agnostic.
We use the GR00T N1.7~\citep{gr00tn1_2025} policy, which generates continuous action distributions via a \textbf{flow-matching action head}.
Leveraging uncertainty-based test-time methods such as MG-Select~\citep{mgselect_2026} and SCALE~\citep{scale_2026} on the GR00T is nontrivial.
We compare LVP against base GR00T and RoboMonkey~\citep{robomonkey_2025} on SimplerEnv (WidowX) in Tab.~\ref{tab4:groot-bridge} and SimplerEnv (Google Robot) in Tab.~\ref{tab5:groot-fractal}.
On SimplerEnv (WidowX), LVP with full tokens achieves a $+5.0\%$ overall success rate increase ($55.0\% \to 60.0\%$).
On SimplerEnv (Google Robot), LVP yields $+6.1\%$ and $+5.6\%$ average success rate boosts under full and pruned visual token budgets, respectively.
Conversely, training-based verifiers like RoboMonkey degrade baseline performance ($55.0\% \to 44.8\%$) due to verifier overfitting, demonstrating the generalization advantages of LVP's training-free self-verification.

\begin{table}[t]
\caption{
Success rate (\%) on the perturbed LIBERO-Plus-Long benchmark under seven domain shifts.
We set $M=392, M'=28$ for MolmoAct2 and $M=64, M'=8$ for GR00T N1.7.
\vspace{-5pt}
}
\label{tab6:libero-plus-long}
\begin{center}
\resizebox{\linewidth}{!}{
\begin{tabular}{lllllllll}
\toprule
& \multicolumn{7}{c}{Perturbations (Success Rate, \%)} & \\
\cmidrule(lr){2-8}
Method & Layout & Camera & Robot & Language & Light & Background & Noise & Average \\
\midrule
MolmoAct2 & 68.6 & 48.0 & 60.1 & 79.6 & 79.6 & 77.2 & 68.4 & 67.6 \\
\textbf{+ LVP (Full tokens)} & 68.9 (+0.3) & 46.5 (-1.5) & 61.6 (+1.5) & \textbf{80.9 (+1.3)} & 80.3 (+0.7) & 81.0 (+3.8) & \textbf{69.7 (+1.3)} & 68.6 (+1.0) \\
\textbf{+ LVP (Pruned)} & \textbf{69.6 (+1.0)} & \textbf{49.2 (+1.2)} & \textbf{63.9 (+3.8)} & 79.1 (-0.5) & \textbf{81.8 (+2.2)} & \textbf{82.7 (+5.5)} & 69.0 (+0.6) & \textbf{69.5 (+1.9)} \\
\midrule
GR00T N1.7 & 47.4 & 33.4 & 46.8 & 71.5 & 67.2 & \textbf{77.9} & 49.9 & 54.7 \\
\textbf{+ LVP (Full tokens)} & 51.9 (+4.5) & \textbf{39.9 (+6.5)} & \textbf{48.9 (+2.1)} & 71.0 (-0.5) & \textbf{71.5 (+4.3)} & 75.1 (-2.8) & 48.1 (-1.8) & \textbf{56.5 (+1.8)} \\
\textbf{+ LVP (Pruned)} & \textbf{57.7 (+10.3)} & 37.5 (+4.1) & 46.1 (-0.7) & \textbf{72.3 (+0.8)} & 67.2 (+0.0) & 74.4 (-1.5) & \textbf{51.2 (+1.3)} & \textbf{56.5 (+1.8)} \\
\bottomrule
\vspace{-25pt}
\end{tabular}
}
\end{center}
\end{table}
\vspace{-5pt}
\paragraph{Out-of-distribution robustness (LIBERO-Plus-Long).}
LIBERO-Plus~\citep{libero-plus_2025} is built on top of LIBERO~\citep{libero_2023} to evaluate how VLA models are robust under seven perturbations: \textit{Objects layout}, \textit{Camera viewpoints}, \textit{Robot initial states}, \textit{Language instructions}, \textit{Light conditions}, \textit{Background textures}, and \textit{Sensor noise}.
We evaluate LVP on the LIBERO-Plus-Long benchmark using the flow-matching policies, MolmoAct2~\citep{molmoact2_2026} and GR00T N1.7~\citep{gr00tn1_2025}.
As shown in Tab.~\ref{tab6:libero-plus-long}, LVP provides robust test-time scaling under distribution shifts.
For MolmoAct2, LVP with token pruning achieves an overall average improvement of $+1.9\%$ (reaching $69.5\%$).
Under the GR00T backbone, LVP maintains a consistent $+1.8\%$ average success rate improvement.
More specifically, we highlight that LVP yields significant improvement under perturbations that alter spatial alignment: \textit{Objects layout}, \textit{Camera viewpoints}, and \textit{Robot initial states}.
Base policies frequently fail under these shifts due to geometric mismatches.
By explicitly projecting trajectory candidates into pixel space via perspective-aware action projection (Sec.~\ref{subsec3.2:projection}), LVP enables the pre-trained VLA to evaluate spatial alignment directly on the image plane.
Under the GR00T backbone, LVP achieves notable gains on camera perturbations ($\mathbf{+6.5\%}$ with full tokens and $\mathbf{+4.1\%}$ with token pruning) and yields a {$\mathbf{+10.3\%}$} \textbf{success rate jump} under layout perturbations.
Similarly, for MolmoAct2, LVP with token pruning improves robustness across these perturbations: robot ($\mathbf{+3.8\%}$), camera ($\mathbf{+1.2\%}$), and layout ($\mathbf{+1.0\%}$).
These results demonstrate that LVP is robust under distribution shifts, especially spatial perturbations.

\vspace{-5pt}
\subsection{Real-World Experiments}
\label{subsec4.2:real-world}
\begin{table}[t]
\caption{
Success rates (\%) on four real-world manipulation tasks using a UR10e robot.
We evaluate GR00T N1.7 with and without LVP ($N=4, M^\prime=8$) under unperturbed and perturbed settings.
\textit{Layout} and \textit{Camera} denote perturbations to object layouts and camera viewpoints, respectively.
\vspace{-5pt}
}
\label{tab:real-world-success}
\begin{center}
\small
\resizebox{\linewidth}{!}{
\begin{tabular}{lllllll}

\toprule
& & \multicolumn{4}{c}{Tasks (Success Rate, \%)} & \\
\cmidrule(lr){3-6}
Perturb. & Model & PnPLemonPlate & StackCube & PressStapler & HangTape & Average \\
\midrule

-- & GR00T N1.7
& 70.8
& 33.3
& 66.7
& 29.2
& 50.0 \\

& \textbf{+ LVP}
& \textbf{83.3 (+12.5)}
& \textbf{62.5 (+29.2)}
& \textbf{70.8 (+4.1)}
& \textbf{58.3 (+29.1)}
& \textbf{68.8 (+18.8)} \\

\midrule

Layout & GR00T N1.7
& 25.0
& 20.8
& 50.0
& 29.2
& 31.3 \\

& \textbf{+ LVP}
& \textbf{45.8 (+20.8)}
& \textbf{41.7 (+20.9)}
& \textbf{54.2 (+4.2)}
& \textbf{45.8 (+16.6)}
& \textbf{46.9 (+15.6)} \\

\midrule

Camera & GR00T N1.7
& 16.7
& 8.3
& 62.5
& 0.0
& 21.9 \\

& \textbf{+ LVP}
& \textbf{33.3 (+16.6)}
& \textbf{12.5 (+4.2)}
& \textbf{66.7 (+4.2)}
& \textbf{20.8 (+20.8)}
& \textbf{33.3 (+11.4)} \\

\bottomrule
\vspace{-20pt}
\end{tabular}
}
\end{center}
\end{table}
We evaluate LVP on a UR10e robot in the real world under both an unperturbed setting and perturbed object layouts and camera viewpoints.
We evaluate four manipulation tasks using a GR00T N1.7~\citep{gr00tn1_2025} trained on 96 demonstrations (24 per task).
For each task, we run 24 evaluation rollouts across 12 initial scene configurations.
Following~\citep{libero-plus_2025}, \textit{Layout} perturbations add a distractor object or shift object positions, while \textit{Camera} perturbations use two different third-person viewpoints unseen during training.
See Appendix~\ref{sec:real-world-details} for details.

\begin{figure}
\centering
\includegraphics[width=1.0\linewidth]{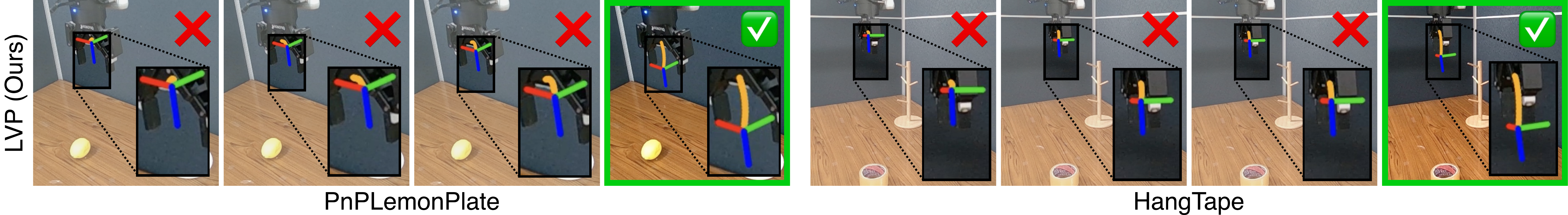}
\caption{
Qualitative results of LVP using GR00T N1.7 backbone on real-world manipulation tasks.
For each task, the four panels show the sampled action candidates, each rendered as a visual prompt: the orange line denotes the future translation and the RGB axes denote the target gripper's orientation.
Our proposed LVP selects the most spatially aligned action candidate (green box).
}
\label{fig:qualitative}
\end{figure}

As shown in Tab.~\ref{tab:real-world-success}, LVP improves performance in both the unperturbed and perturbed settings.
In the unperturbed setting, LVP yields larger gains over the base GR00T N1.7 model on challenging tasks (i.e., StackCube and HangTape), suggesting that LVP is beneficial for tasks requiring precise manipulation.
Moreover, the consistent gains under both perturbations suggest LVP's robustness to changes in scene configuration and viewpoint.
Qualitative results in Fig.~\ref{fig:qualitative} suggest that LVP selects the most proper action candidate, improving spatial alignment capability of the base policy.
See Fig.~\ref{fig:qualitative_appendix} in Appendix for more qualitative samples.

\vspace{-3pt}
\subsection{Ablation Studies and Analyses}
\label{subsec4.3:ablation}
\vspace{-2pt}
\begin{figure}[t]
\begin{minipage}{0.45\linewidth}
\centering
\captionof{table}{
Ablation study on SimplerEnv (WidowX) using GR00T N1.7 backbone.
We compare our Full LVP to the variants of visual prompting (A-C), and the variants of likelihood-based verification (D-E).
}
\label{tab7:ablation}
\resizebox{1.0\linewidth}{!}{
\begin{tabular}{ll}
\toprule
Method & Average (\%) \\
\midrule
GR00T N1.7 & 55.0 \\
\midrule
(A) raw action parameters & 55.6 (+0.6) \\
(B) only translation & 55.1 (+0.1) \\
(C) only rotation & 57.0 (+2.0) \\
\midrule
(D) binary VQA (yes/no) & 54.1 (-0.9) \\
(E) argmax choice & 57.1 (+2.1) \\
\midrule
\textbf{Full LVP} & \textbf{60.0 (+5.0)} \\
\bottomrule
\end{tabular}
}
\end{minipage}
\hfill
\begin{minipage}{0.45\linewidth}
\centering
\includegraphics[width=1.0\linewidth]{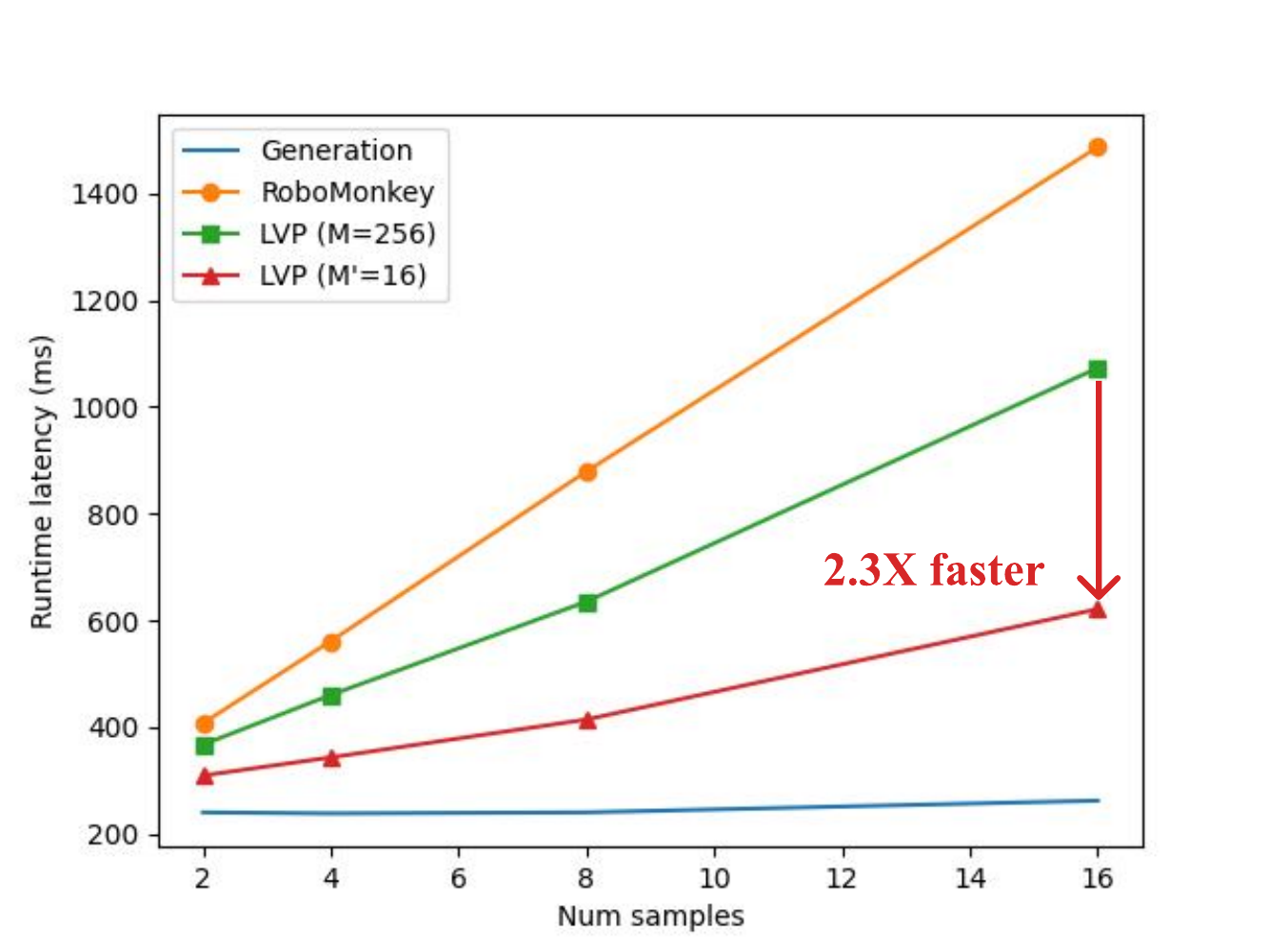}
\captionof{figure}{
Runtime latency profiling (ms) across varying numbers of action candidates.
We report generation latency of OpenVLA with prefix KV-caching and verification latency of LVP and RoboMonkey.
}
\label{fig:latency}
\end{minipage}
\end{figure}
We validate the effectiveness of the proposed components of Likelihood-Based Visual Prompting (LVP) framework: (1) perspective-aware action projection, (2) token-likelihood-based verification, and (3) attention-guided token pruning.

We compare perspective-aware action projection (Sec.~\ref{subsec3.2:projection}) against alternatives in Tab.~\ref{tab7:ablation}: (A) query the raw action parameters as text with original image, (B) use only translation overlay, and (C) use only rotation overlay at final location.
Providing raw action parameters as text (Variant A) yields only a $+0.6\%$ improvement over the base policy.
This highlights that vision-language backbones possess dense spatial reasoning capabilities over images, while they struggle to understand numerical vectors.
While rendering only translational trajectory (Variant B) achieves an average success rate of $55.1\%$, suffering on orientation-sensitive tasks, rendering only rotation axes (Variant C) improves average performance to $57.0\%$.
Combining both translation and rotation achieves the best performance, providing complete spatial clarity for the verification.

Next, we compare token likelihood-based verification (Sec.~\ref{subsec3.3:likelihood}) against different scoring functions in Tab.~\ref{tab7:ablation}: (D) query the binary prompt (\textit{Is this action correct? Choose: ``Yes", ``No"}) and evaluates $P_\theta(\text{``Yes"} \mid I_i, q) - P_\theta(\text{``No"} \mid I_i, q)$ and (E) query the 4-choice prompt (\textit{Poor, Fair, Good, Excellent}) but selects candidates based solely on the single highest token logit ($\arg\max_{v_k} P_\theta(v_k \mid I_i, q)$).
Reframing verification as a coarse binary question (Variant D) degrades performance below the base policy because it cannot differentiate between subtle trajectory qualities.
Using a hard argmax choice (Variant E) improves $+2.1\%$ over the base policy, but our token likelihood-based verification outperforms this variant by constructing a smooth, fine-grained rewards.

To evaluate the efficiency gains of attention-guided token pruning (Sec.~\ref{subsec3.4:pruning}), we profile the runtime latency of LVP against RoboMonkey~\citep{robomonkey_2025} in Fig.~\ref{fig:latency}.
First, we reduce generation latency of VLA models by leveraging a prefix KV-cache and batch-wise parallel decoding.
The action generation phase maintains a near-constant latency of $\sim 240\text{ms}$ to $262\text{ms}$ as the number of samples increases from $N=2$ to $N=16$. 
Our proposed attention-guided token pruning dramatically decreases verification latency from $811\text{ms}$ to $359\text{ms}$ for $N=16$ samples, achieving a $\mathbf{2.26\times}$ \textbf{speedup}.
Compared to RoboMonkey, LVP ($M=256$ and $M'=16$) does not only operate much faster in inference time, but also does not require any additional training.

\begin{table}[t]
\caption{
Candidate-level score validation and tie analysis on GR00T N1.7 (WidowX).
\textit{Candidate pool average} reports mean success rate across all candidate pools, and \textit{Oracle selection} selects a candidate with the best downstream success rate in each pool.
\vspace{-5pt}
}
\label{tab:candidate}
\begin{center}
\resizebox{\linewidth}{!}{
\begin{tabular}{lllll}
\toprule
\multirow{2}{*}{Verification method} & Argmax selection & Mean success & Mean success & Avg. score ties \\
 & success & ($\text{score} \ge 0.5$) & ($\text{score} < 0.5$) & per pool ($N=16$) \\
\midrule
Candidate pool average & 56.6\% & -- & -- & -- \\
Oracle selection & \textbf{86.3\%} & -- & -- & -- \\
\midrule
LLaVA-7B baseline & 51.3\% & 57.1\% & 56.4\% & \textbf{1.00} \\
Binary VQA ablation & 53.8\% & 56.5\% & 54.3\% & 3.00 \\
Argmax choice ablation & 53.4\% & -- & -- & 14.82 \\
\textbf{LVP (Ours)} & \textbf{55.0\%} & \textbf{57.6\%} & 56.1\% & \textbf{1.18} \\
\bottomrule
\vspace{-25pt}
\end{tabular}
}
\end{center}
\end{table}
\subsection{Candidate-Level Score Validation}
To directly validate whether our proposed self-verification scores reflect downstream execution quality, we conduct a candidate-level evaluation on GR00T N1.7 in SimplerEnv (WidowX).
We select 10 representative simulation states. For each state, we sample a pool of $N=16$ action candidates and execute individual candidates using a vanilla GR00T N1.7 backbone across 8 random seeds.
In Tab.~\ref{tab:candidate}, we compare LVP against an external LLaVA-7B~\citep{llava_2023} VLM verifier, which is a base VLM of RoboMonkey~\citep{robomonkey_2025} verifier, and scoring ablations in Sec.~\ref{subsec4.3:ablation} (binary VQA \& argmax choice).
We normalize scores per state to demonstrate score-to-quality correlation.

Our quantitative analysis reveals that:
\begin{enumerate}
    \item \textbf{Positive Score-to-Quality Correlation:} Candidates assigned high normalized LVP scores ($\text{score} \ge 0.5$) achieve a $57.6\%$ success rate compared to low-scoring candidates ($56.1\%$) and the overall pool average ($56.6\%$). 
    This confirms that LVP's score reliably correlates with ground-truth downstream execution quality.
    \item \textbf{Tie-Breaking Analysis:} Argmax choice ablation suffers from large score ties $14.82$, collapsing selection to random choice.
    In contrast, LVP reduces score ties to $1.18$, proving that our continuous soft expected utility over localized token probabilities is essential for fine-grained candidate ranking.
    \item \textbf{Oracle Gap:} The gap between LVP's top selection ($55.0\%$) and the Oracle selection ($86.3\%$) illustrates that while likelihood verification provides a strong zero-shot ranking signal, soft likelihoods are not perfect ground-truth verifiers.
    As the candidate pool expands ($N=16$), the chance of sampling \textbf{noisy false positives} increases.
    We expect that replacing strict argmax selection with soft sampling over verification scores will reduce the probability of selecting noisy false positives and stabilize test-time scaling as $N$ grows.
\end{enumerate}

\subsection{Bridging the Action-Perception Gap: Why Self-Verification Succeeds}
A fundamental question arises regarding test-time self-verification: \textit{If a pre-trained VLA policy fails during initial action generation, how can the model itself correctly verify action candidates?} 

If policy failures were primarily caused by a lack of spatial reasoning within the underlying VLM backbone, self-verification would fail to yield performance gains.
However, Tab.~\ref{tab7:ablation} shows that the underlying VLM understands action-related visual prompts and improves the performance by action verification, similar to PIVOT~\citep{pivot_2024}.
Even though VLA backbones are fine-tuned with robotics data, our experimental results demonstrate that the underlying VLM might preserve the original spatial-semantic understanding.
Therefore, we assume that base VLA failures stem from an \textbf{action-perception representation gap} inherent in current VLA training.

This representation gap manifests from a structural imbalance in training spaces:
\begin{enumerate}
    \item \textbf{VLM Visual-Semantic Space:} The underlying VLM backbone is pre-trained on massive, web-scale multimodal datasets, endowing it with rich, fine-grained 2D spatial reasoning and semantic grounding capabilities over visual inputs.
    \item \textbf{Action Decoder Parameter Space:} Conversely, the policy's action decoder (e.g., MLP heads or flow-matching networks) is trained on comparatively constrained robotics datasets.
    The action decoder often struggles to map continuous 3D coordinate trajectories accurately, leading to spatial misalignment during single-sample generation.
\end{enumerate}

LVP directly bridges this representation gap by using 3D-to-2D perspective projection to map action candidates $\{a_i\}_{i=1}^N$ back into the VLM's native \textbf{2D visual-semantic space}.
By transforming candidates into spatial visual prompt overlays $I_i = \Pi(a_i, I)$, the verification task is reframed as an evaluative Visual Question Answering (VQA) task.
This allows the underlying VLM backbone to inspect the physical trajectory candidates in its native visual-semantic space.
See Appendix~\ref{sec:vlm_analysis} for qualitative analysis of VLM's spatial reasoning capability.

\paragraph{Inherent self-verification vs. external VLM verifiers.}
To validate whether the performance gains stem from inherent self-verification rather than generic VLM visual grading, we conduct comparative experiments across OpenVLA~\cite{openvla_2024} and MolmoAct~\cite{molmoact_2026}.
For fair comparison, we select the base VLM models (Prismatic-7B~\citep{prismatic_2024} for OpenVLA, Molmo-7B~\citep{molmo_2025} for MolmoAct) as external VLM verifiers.
We obtain verification scores with VLM verifiers using LVP pipeline, except visual token pruning.
As shown in Tab.~\ref{tab3:molmoact} and Tab.~\ref{tab2:libero}, LVP achieves superior success rates compared to external VLM verifiers across evaluated benchmarks.
While VLM models exhibit general-purpose visual reasoning, VLA backbones acquire \textbf{robotics-aligned perception} through domain-specific action supervision, developing fine-grained spatial alignment to manipulation affordances.
Consequently, inherent VLA self-verification provides a more accurate verification signal for its own candidate proposals while reusing the model's existing parameters without external model overhead and enabling efficient visual token pruning.
\section{Conclusion}
\label{Sec5:conclusion}
We introduce \textbf{Likelihood-Based Visual Prompting (LVP)}, a training-free, verifier-free, and decoder-agnostic test-time scaling framework for Vision-Language-Action (VLA) models.
LVP demonstrates that generalist VLA policies possess an inherent, zero-shot capacity for self-verification without requiring additional verifier networks, value function training, or policy fine-tuning.
By projecting 3D action candidates into 2D image space as spatial visual prompts, LVP converts raw robotic parameters into explicit visual signals legible to the underlying Vision-Language Model (VLM) backbone.
Reframing action verification as an evaluative Visual Question Answering (VQA) task, LVP extracts conditional token log-probabilities to derive continuous, well-calibrated expected utility scores for trajectory candidate ranking.
Furthermore, to make multi-sample verification computationally efficient for closed-loop real-world execution, we introduce a visual token pruning strategy that combines action-generation attention saliency with prompt-difference masking.
Our extensive evaluations across diverse VLA backbones and simulated/real-world benchmarks validate the effectiveness and generality of LVP.

\subsection*{AI use statement}
In this work, we use generative AI tools for drafting the paper, polishing writing, and code implementation.
We have reviewed all AI-assisted work.
LLM-generated code and draft was verified.
We take responsibility for the final content of this work, including text, claims or artifacts produced with the aid of generative AI.


\bibliography{iclr2027_conference}
\bibliographystyle{iclr2027_conference}
\newpage
\appendix

\begin{table}[h]
\caption{
Comparison of test-time scaling (TTS) methods for Vision-Language-Action (VLA) models.
Existing approaches require training external verifier models (V-GPS~\citep{vgps_2024}, RoboMonkey~\citep{robomonkey_2025}, TACO~\citep{taco_2025}), fine-tuning the base policy (MG-Select~\citep{mgselect_2026}), or are restricted solely to autoregressive decoders (SCALE~\citep{scale_2026}, MG-Select~\citep{mgselect_2026}).
In contrast, \textbf{LVP (Ours)} requires no additional training or fine-tuning, natively supports both autoregressive and non-autoregressive (diffusion/flow-matching) action decoders, and performs zero-shot verification via visual prompts.
}
\label{tab1:prior_works}
\begin{center}
\resizebox{\linewidth}{!}{
\begin{tabular}{lcccc}
\toprule
Method & Signal & Enhancement & Additional Training & VLA Architecture Support \\
\midrule

V-GPS, RoboMonkey, TACO & Auxiliary verifier & Sample \& verification & Train verifier model & \textbf{Autoregressive \& Diffusion/Flow} \\
MG-Select & Self-uncertainty & Sample \& verification & Fine-tune VLA model & Autoregressive \\
SCALE & Self-uncertainty & Perception \& sample & \textbf{None} & Autoregressive \\
\rowcolor{blue!10} LVP (Ours) & Visual prompt & Sample \& verification & \textbf{None} & \textbf{Autoregressive \& Diffusion/Flow} \\
\bottomrule
\end{tabular}
}
\end{center}
\end{table}

\begin{figure}
\centering
\includegraphics[width=1.0\linewidth]{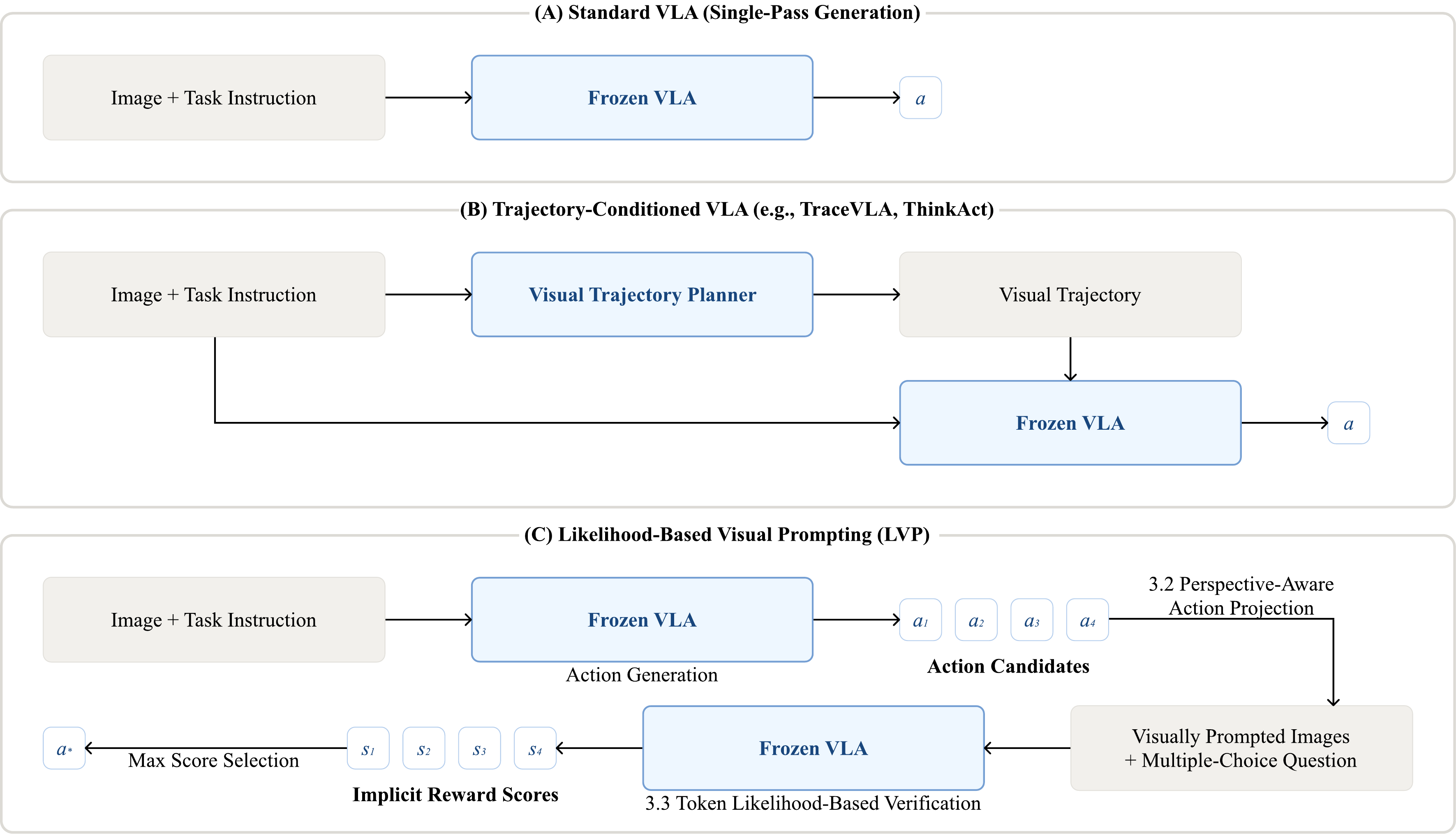}
\caption{
Conceptual comparison of visual prompt utilization across VLA paradigms.
\textbf{(A) Standard VLA:} Directly maps camera observations to 3D actions in a single pass.
\textbf{(B) Trajectory-Conditioned VLA (e.g., TraceVLA~\citep{tracevla_2025}, ThinkAct~\citep{thinkact_2025}):} Uses an external visual module or latent planner to generate a 2D/3D visual trajectory \textit{before} action generation to guide the policy.
\textbf{(C) Likelihood-Based Visual Prompting (LVP, Ours):} Reverses this flow by projecting action candidates $\{a_i\}$ into pixel space as visual prompts $\{I_i\}$ \textit{after} action proposal generation.
The VLA itself evaluates these spatial overlays zero-shot via VQA token likelihoods, enabling test-time self-verification.
}
\label{fig:visual_prompt}
\end{figure}

\begin{figure}
\centering
\includegraphics[width=0.9\linewidth]{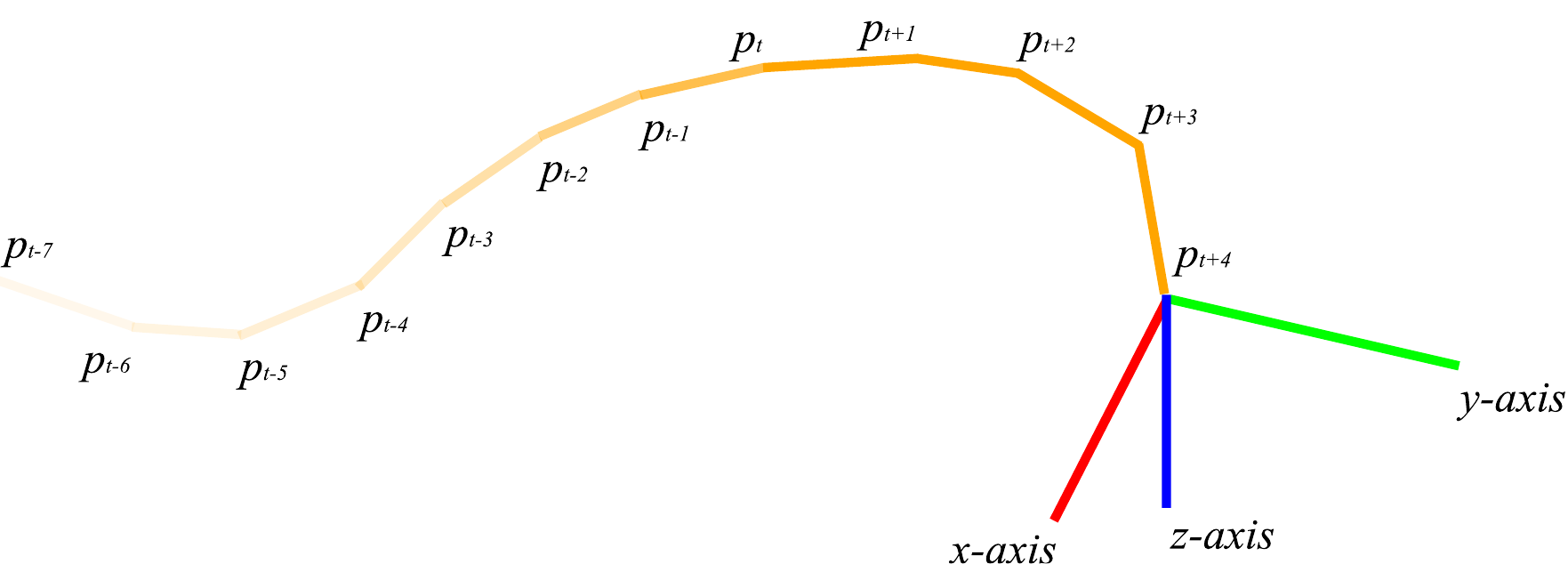}
\caption{
Structure of our visual prompts.
We visualize historical translation as gradually transparent orange lines, and future translation as orange lines, supporting arbitrary length of \textit{action chunk}.
At the final location, the target gripper's orientation is rendered by a tri-axial RGB coordinate. 
}
\label{fig:structure}
\end{figure}

\begin{figure}
\centering
\begin{tcolorbox}[colback=gray!5,colframe=gray!50,arc=2mm,title=\textbf{LVP Evaluative Prompt Template $q(g)$}]
\small
Given the task, \texttt{\{task\_instruction\}}, \\
Robot action is visualized on the image. \\
Orange lines are future translation of the robot arms. \\
The future gripper rotation is overlaid as axis markers: X=red, Y=green, Z=blue. \\
Please evaluate the quality of robot action. \\
Choose one option: ``Poor'', ``Fair'', ``Good'', ``Excellent''.
\end{tcolorbox}
\caption{The ordinal multiple-choice question (MCQ) template used to prompt the VLA model in action verification stage.}
\label{fig:prompt_template}
\end{figure}

\section{Implementation Details}

\subsection{Hardware and Computing Infrastructure}
All simulation evaluations are conducted on an NVIDIA RTX 4090 GPU (24\,GB VRAM).
Candidate sampling and token likelihood verification leverage batch-wise decoding.

\subsection{Detailed Perspective-Aware 3D-to-2D Action Projection}
\label{secA:projection}

In this section, we introduce the camera projection and rendering pipeline that maps 3D action trajectories into 2D visual prompts overlaying the observation.

\paragraph{3D robotic parameters.}
The current state of robotic arm can be represented as a homogeneous transformation matrix $\mathbf{T}^{\text{robot}}_t \in \text{SE}(3)$:
\begin{equation}
    \mathbf{T}^{\text{robot}}_t = \begin{bmatrix} \mathbf{R}_t & \mathbf{t}_t \\ \mathbf{0}_{1 \times 3} & 1 \end{bmatrix},
\end{equation}
where $\mathbf{R}_t \in \text{SO}(3)$ represents the rotation of end-effector, and $\mathbf{t}_t \in \mathbb{R}^{3 \times 1}$ represents the translation of end-effector.
An action candidate $a_i$ predicted by the VLA model is defined as:
\begin{equation}
    a_i = [\Delta x, \Delta y, \Delta z, \Delta \phi, \Delta \theta, \Delta \psi, s^{\text{grip}}]^T \in \mathcal{A},
\end{equation}
where $[\Delta x, \Delta y, \Delta z]^T$ represents the translational displacement, $[\Delta \phi, \Delta \theta, \Delta \psi]^T$ represents the rotational end-effector delta angles (roll, pitch, yaw), and $s^{\text{grip}} \in \{0, 1\}$ represents the binary gripper open/close state.
We construct the relative transformation delta matrix $\Delta\mathbf{T}(a_i) \in \text{SE}(3)$ from these action parameters and compute the future pose as:
\begin{equation}
    \mathbf{T}^{\text{robot}}_{t+1} = \mathbf{T}^{\text{robot}}_{t} \cdot \Delta\mathbf{T}(a_i).
\end{equation}

\paragraph{Camera projection.}
Next, we transform 3D points $\mathbf{x}$ from the robot coordinate to the camera coordinate using the camera extrinsic parameters, $\mathbf{T}^{\text{camera}}_{\text{robot}} = \begin{bmatrix} \mathbf{R}_{\text{ext}} & \mathbf{t}_{\text{ext}} \\ \mathbf{0}_{1 \times 3} & 1 \end{bmatrix} \in \text{SE}(3)$:
\begin{equation}
    [ x_t^{\text{camera}}, y_t^{\text{camera}}, z_t^{\text{camera}}, 1 ]^T = \mathbf{T}^{\text{camera}}_{\text{robot}} \cdot \mathbf{T}^{\text{robot}}_t \begin{bmatrix} \mathbf{x} \\ 1 \end{bmatrix}.
\end{equation}
We transform 3D points corresponding to the origin $\mathbf{x}_{origin}= [ 0, 0, 0]^T$, x-axis $\mathbf{x}_{x-axis}=[0.05,0,0]^T$, y-axis $\mathbf{x}_{y-axis}=[0,0.05,0]^T$, and z-axis $\mathbf{x}_{z-axis}=[0,0,0.05]^T$.
Let $\mathbf{p}_t^{\text{camera}} = [x_t^{\text{camera}}, y_t^{\text{camera}}, z_t^{\text{camera}}]^T$.
Using the camera intrinsic matrix $\mathbf{K} \in \mathbb{R}^{3 \times 3}$, we map these points into the 2D projective space:
\begin{equation}
    \mathbf{w}_t = \begin{bmatrix} w_{t,1} & w_{t,2} & w_{t,3} \end{bmatrix}^T = \mathbf{K} \mathbf{p}_t^{\text{camera}}.
\end{equation}
The final pixel coordinate $\mathbf{u}_t = [u_t, v_t]^T \in \mathcal{U}$ on the image is obtained via perspective division:
\begin{equation}
    u_t = \frac{w_{t,1}}{w_{t,3}}, \quad v_t = \frac{w_{t,2}}{w_{t,3}}.
\end{equation}

\paragraph{Visual prompt rendering.}
To effectively encode the current state and action candidate, we design structured visual prompting.
The translational trajectory is rendered by a sequence of orange lines and the target gripper's orientation is rendered by a tri-axial RGB coordinate (X=red, Y=green, Z=blue).
We can acquire $N$ visually prompted observations for each corresponding candidate:
\begin{equation}
    \{I_i\}_{i=1}^N = \Pi (\{a_i\}_{i=1}^N, I),
\end{equation}
where $\Pi$ represents the projection function.
By rendering the 3D robotic parameters into visual pixel-space overlays, we can fully exploit the VLM's spatial understanding capability.
While action candidate $a_i$ jointly predicts the binary gripper open/close command $s^{\text{grip}}$, our visual prompt rendering mainly focuses on the 3D translational trajectory and terminal 3D orientation to evaluate geometric alignment on the 2D image plane.
Fig.~\ref{fig:structure} demonstrates visual prompt overlay examples.

\subsection{Detailed Token Likelihood-Based Verification}
\label{sec:verification}
Verification is structured as a single-turn, multiple-choice Visual Question Answering (VQA) query fed to the frozen VLA model.
The complete text prompt template, which consists of the task instruction, information of visual overlays, and multiple choices, is illustrated in Fig.~\ref{fig:prompt_template}.
We obtain a normalized conditional probability distribution (Eq.~\ref{eq:localized_softmax}) from the conditional next-token probabilities over the vocabulary set $\mathcal{V} = \{v_{\text{Poor}}, v_{\text{Fair}}, v_{\text{Good}}, v_{\text{Excellent}}\}$.
The implicit reward score $\mathcal{S}(a_i)$ is formulated as Eq.~\ref{eq:expected_utility}, where the utility mapping is:
\begin{equation}
    \mathcal{W}(v_{\text{Poor}}) = -3, \mathcal{W}(v_{\text{Fair}}) = -1, \mathcal{W}(v_{\text{Good}}) = 1, \mathcal{W}(v_{\text{Excellent}}) = 3.
\end{equation}

\subsection{Detailed Attention-Guided Visual Token Pruning}
\label{sec:detailed_pruning}
This section details the attention extraction and prompt-difference token selection mechanism.

\paragraph{Action-Generation Attention Extraction.}
During the \textbf{Action Generation Stage}, the input token sequence fed to the transformer decoder is formatted as:
\begin{equation}
    \mathbf{T}_{\text{gen}} = [\mathbf{X}_{\text{vis}} \,\|\, \mathbf{X}_{\text{instruct}} \,\|\, \mathbf{X}_{\text{action}}],
\end{equation}
where $\mathbf{X}_{\text{vis}} = \{x_j^v\}_{j=1}^M$ represents the full sequence of $M$ visual patch tokens (e.g., $M=256$), $\mathbf{X}_{\text{instruct}}$ contains the tokenized natural language task instruction, and $\mathbf{X}_{\text{action}}$ contains the generated action tokens or embeddings.

During the forward pass of action generation, we extract the attention weights allocated from the predicted action tokens $x^a \in \mathbf{X}_{\text{action}}$ to each visual token $x_j^v \in \mathbf{X}_{\text{vis}}$.
For a specific transformer layer $l$, the attention weight assigned to the $j$-th visual token is denoted as $\text{Attn}^{(l)}(x^a \to x_j^v)$.
To capture high-level task semantics, we define the cumulative attention score $A_j$ by averaging attention weights across the $\mathcal{L}$ decoder layers:
\begin{equation}
    A_j = \frac{1}{|\mathcal{L}|} \sum_{l \in \mathcal{L}} \text{Attn}^{(l)}(x^a \to x_j^v).
\end{equation}
The resulting vector $\mathbf{A} = [A_1, A_2, \dots, A_M]^T \in \mathbb{R}^M$ serves as an implicit spatial saliency mask, highlighting image regions corresponding to the robot arm and target manipulation objects while assigning low values to static background regions.

\paragraph{Task-Salient Visual Token Selection.}
Using the cumulative attention vector $\mathbf{A}$, we select the $M'$ visual tokens with the highest attention values ($M' \ll M$, e.g., $M' =16$):
\begin{equation}
    \mathbf{X}_{\text{vis}}^{\text{attn}} = \text{Top-}M'(\{x_j^v\}_{j=1}^M, \mathbf{A}).
\end{equation}

\paragraph{Prompt-Difference Token Selection.}
Because visual prompt overlays (orange trajectory paths and RGB orientation coordinate frames) are rendered onto the observation image \textit{after} the initial action generation pass, the attention weights in $\mathbf{A}$ do not account for these newly added pixels.

To isolate and retain visual prompt features, we pass both the original unprompted image $I$ and the visually prompted image $I_i = \Pi(a_i, I)$ through the visual encoder.
Let $\mathbf{X}_{\text{vis}}^{\text{original}} \in \mathbb{R}^{M \times d}$ and $\mathbf{X}_{\text{vis}} \in \mathbb{R}^{M \times d}$ denote their corresponding $d$-dimensional visual token embedding matrices.
We compute the element-wise $\ell_2$-norm difference between these embedding sequences:
\begin{equation}
    D_j = \|\mathbf{x}_{j,\text{vis}} - \mathbf{x}_{j,\text{vis}}^{\text{original}}\|_2 \quad \text{for } j \in \{1, \dots, M\}.
\end{equation}
The magnitude $D_j$ directly measures the spatial embedding shift introduced by rendering the visual overlay at patch $j$.
We then extract the top-$M'$ prompt-affected visual tokens using the difference vector $\mathbf{D} = [D_1, \dots, D_M]^T$:
\begin{equation}
    \mathbf{X}_{\text{vis}}^{\text{prompt}} = \text{Top-}M'(\{x_j^v\}_{j=1}^M, \mathbf{D}).
\end{equation}

\paragraph{Dual-Selection Union and Verification.}
Finally, we compute the set union of the task-salient tokens and prompt-salient tokens to form the pruned visual token set:
\begin{equation}
    \mathbf{X}_{\text{vis}}^{\text{pruned}} = \mathbf{X}_{\text{vis}}^{\text{attn}} \cup \mathbf{X}_{\text{vis}}^{\text{prompt}}.
\end{equation}
This union set $\mathbf{X}_{\text{vis}}^{\text{pruned}}$ is fed to the VLA in its verification stage alongside the evaluative VQA question $q(g)$.
By eliminating background tokens while guaranteeing the inclusion of both task-relevant objects and spatial prompt overlays, LVP reduces the transformer self-attention sequence length, enabling fast, low-latency test-time verification.

\subsection{Model Bacbkones and Pre-trained Checkpoints}
\label{sec:backbones}
All evaluations are performed using officially released pre-trained weights for the respective VLA backbones without fine-tuning:
\begin{itemize}
    \item \textbf{OpenVLA~\citep{openvla_2024}:} Autoregressive VLA backbone using Prismatic~\citep{prismatic_2024} VLM.
    Evaluated using the official OpenVLA checkpoints on the standard LIBERO suites (\href{https://huggingface.co/openvla/openvla-7b-finetuned-libero-spatial}{Spatial}, \href{https://huggingface.co/openvla/openvla-7b-finetuned-libero-object}{Object}, \href{https://huggingface.co/openvla/openvla-7b-finetuned-libero-goal}{Goal}, and \href{https://huggingface.co/openvla/openvla-7b-finetuned-libero-10}{Long}).
    \item \textbf{MolmoAct~\citep{molmoact_2026}:} Autoregressive VLM backbone using Molmo~\citep{molmo_2025} VLM.
    Evaluated using the officially released \href{https://huggingface.co/allenai/MolmoAct-7B-D-Pretrain-0812}{zero-shot} and \href{https://huggingface.co/allenai/MolmoAct-7B-D-Pretrain-RT-1-0812}{fine-tuned} MolmoAct checkpoints on the SimplerEnv (Google Robot) benchmark.
    \item \textbf{MolmoAct2~\citep{molmoact2_2026}:} Flow-matching based VLA backbone using Molmo2-ER~\citep{molmo2_2026} VLM.
    Evaluated using the official \href{https://huggingface.co/allenai/MolmoAct2-LIBERO}{MolmoAct2} checkpoint on the LIBERO-Plus-Long benchmark.
    \item \textbf{GR00T N1.7~\citep{gr00tn1_2025}:} Flow-matching based VLA backbone using Cosmos-Reason2~\citep{cosmos_2025} VLM.
    Evaluated using the official GR00T N1.7 checkpoints on the \href{https://huggingface.co/nvidia/GR00T-N1.7-SimplerEnv-Bridge}{SimplerEnv (WidowX)}, \href{https://huggingface.co/nvidia/GR00T-N1.7-SimplerEnv-Fractal}{SimplerEnv (Google Robot)}, and \href{https://huggingface.co/nvidia/gr00t17-lerobot-libero_10-640}{LIBERO-Plus-Long} benchmarks.
\end{itemize}

We mainly use shared weights for both action generation and action verification.
OpenVLA~\citep{openvla_2024} and MolmoAct~\citep{molmoact_2026}, which are autoregressive VLA backbones, extends the original vocabulary of language tokenizer.
Therefore, we can natively acquire the next-token logits for text tokens.
MolmoAct2~\citep{molmoact2_2026} backbone predicts depth tokens in autoregressive manner before generating action candidates with flow-matching decoder.
We leverage the lm head similar to the autoregressive policies.
On the other hand, GR00T N1.7~\citep{gr00tn1_2025} backbone originally loads only the early layers of the VLM backbone and flow-matching decoder generates action candidates conditioned by the intermediate features.
We load the full VLM backbone (Cosmos-Reason2-2B) to acquire the next-token logits.

\subsection{Baseline Details}
\label{sec:baselines}
In Tab.~\ref{tab3:molmoact}, we evaluate SCALE~\citep{scale_2026} following the official \href{https://github.com/snumprlab/scale}{implementation}.
In Tab.~\ref{tab4:groot-bridge}, we evaluate RoboMonkey~\citep{robomonkey_2025} using the official \href{https://huggingface.co/robomonkey-vla/monkey-verifier-7b}{checkpoint} and following the official \href{https://github.com/robomonkey-vla/RoboMonkey}{implementation}.
The action verifier is trained on synthetic action candidates generated by OpenVLA~\citep{openvla_2024} policy.
The performance degradation demonstrates that training-based verifiers are not generalizable beyond the training action distribution.

\subsection{Number of Candidates}
\label{secB:results}

In Tab.~\ref{taba1:libero}, Tab.~\ref{taba2:groot}, and Tab.~\ref{taba3:libero-plus-long}, we report success rates of LVP on the simulation benchmark across varying numbers of action candidates.
\textbf{Combined Avg.} reports the mean success rate averaged across both full-token and pruned-token budgets.
We report \colorbox{blue!10}{the best result} for each setting in the main quantitative evaluation.
Crucially, scaling test-time compute does not monotonically improve performance because verifier feedback inherently contains noise.
We observe a task-complexity trade-off when scaling the candidate sample size $N$:
for simpler tasks, a smaller $N$ prevents noisy candidate evaluations from degrading a reliable baseline policy.
Conversely, for challenging or out-of-distribution tasks where the base policy struggles, a larger $N$ expands trajectory exploration, enabling the verifier to identify successful execution paths that the base policy rarely proposes in a single sample.
Based on these full empirical results, $N=4$ offers an optimal trade-off between task accuracy and inference efficiency, which we adopt as the standard setting for Tab.~\ref{tab3:molmoact} and Tab.~\ref{tab:real-world-success}.

\section{Additional Simulation Experiments}
\label{sec:openvla}
\begin{table}[t]
\caption{
Success rate comparisons (\%) on the LIBERO benchmark using the OpenVLA backbone.
We compare LVP using a full token budget ($M=256$) and our pruned token budget ($M'=16$) against base OpenVLA and prior test-time methods.
An asterisk (*) denotes results reproduced by utilizing officially released checkpoints.
}
\label{tab2:libero}
\begin{center}
\resizebox{\linewidth}{!}{
\begin{tabular}{llllll}
\toprule
& \multicolumn{4}{c}{Task suites (Success Rate, \%)} & \\
\cmidrule(lr){2-5}
Method & Spatial & Object & Goal & Long & Average \\
\midrule
OpenVLA* & \underline{86.2} & 86.2 & 77.7 & 52.7 & 75.7 \\
+ RoboMonkey & -- & -- & -- & 56.5 (+3.8) & -- \\
+ TACO & -- & -- & -- & 60.0 (+7.3) & -- \\
+ MG-Select & 81.7 (-4.5) & 72.5 (-13.7) & 73.6 (-4.1) & 55.4 (+2.7) & 70.8 (-4.9) \\
+ SCALE & \textbf{89.5 (+3.3)} & \textbf{91.0 (+4.8)} & \textbf{82.3 (+4.6)} & \textbf{63.3 (+10.6)} & \textbf{81.5 (+5.8)} \\
\midrule
+ LVP (w/ Prismatic-7B VLM) & -- & -- & -- & 58.8 (+6.1) & -- \\
\textbf{+ LVP (Full tokens)} & 85.0 (-1.2) & \underline{89.4 (+3.2)} & 76.6 (-1.1) & \underline{61.2 (+8.5)} & 78.1 (+2.4) \\
\textbf{+ LVP (Pruned)} & 84.8 (-1.4) & 86.6 (+0.4) & \underline{81.0 (+3.3)} & 61.0 (+8.3) & \underline{78.4 (+2.7)} \\
\bottomrule
\end{tabular}
}
\end{center}
\end{table}
\paragraph{LIBERO benchmark.}
We evaluate LVP using the OpenVLA~\citep{openvla_2024} backbone on the LIBERO~\citep{libero_2023} benchmark, which covers four distinct robot capabilities: reasoning about spatial relations (\textit{Spatial}), manipulating different objects (\textit{Object}), completing goal (\textit{Goal}), and reasoning long-horizon (\textit{Long}).
We compare LVP against state-of-the-art test-time baselines in Tab.~\ref{tab2:libero}.
Our framework increases the average success rate from $75.7\%$ of the baseline OpenVLA policy to $78.1\%$ (full tokens) and $78.4\%$ (with $16$-token attention-guided pruning).
Crucially, LVP outperforms established verifier-based baselines, RoboMonkey~\citep{robomonkey_2025} and TACO~\citep{taco_2025} on the LIBERO-Long tasks without requiring any downstream verifier training.
While SCALE~\citep{scale_2026} achieves a higher average of $81.5\%$, it is strictly restricted to autoregressive policies due to its self-uncertainty formulation.
In contrast, LVP demonstrates competitive performance while achieving decoder-agnostic paradigm.

\section{Details on Real-world Experiments}
\label{sec:real-world-details}
\paragraph{Robot and policy setup.}
We use a 6-DoF UR10e robot equipped with a Robotiq 2F-85 gripper.
The VLA policy takes as input the two RGB images, a language instruction, and absolute joint proprioceptive states.
For visual observations, we use RealSense D455 cameras for both third-person and wrist views, with images resized to $224 \times 224$.
The policy predicts action chunks of 30 steps and executes the first 15 steps before replanning.
Actions are executed at 30 Hz.

\paragraph{Camera extrinsic calibration.}
We perform extrinsic calibration of the third-person camera for action trajectory projection in LVP.
Specifically, we hold an ArUco~\citep{aruco_2014} board with four markers using the gripper and collect 10 calibration poses around the home pose: $\pm15^\circ$ rotations in roll, pitch, and yaw, and $\pm10$ cm translations along the $x$- and $y$-axes.
These poses are used to compute the camera-to-robot transformation matrix.

\paragraph{Task setup.}
The following four tasks and instructions are used throughout the experiments:
\begin{itemize}
\item \textbf{PnPLemonPlate}: \texttt{put the lemon on the plate}
\item \textbf{StackCube}: \texttt{stack the red cube on the green cube}
\item \textbf{PressStapler}: \texttt{press the stapler}
\item \textbf{HangTape}: \texttt{hang the tape on the \{top/bottom\} peg}
\end{itemize}

Each task includes 12 predefined scene configurations defined by different object poses.

\paragraph{Training and evaluation.}
We collect 96 teleoperated demonstrations (24 per task) using GELLO~\citep{gello_2024}, recorded at 30 Hz.
We train GR00T N1.7~\citep{gr00tn1_2025} for 20,000 steps using two NVIDIA H100 GPUs.
During evaluation, inference is performed on an NVIDIA RTX Pro 5000 GPU.
For each task, we run 24 evaluation rollouts across the 12 predefined scene configurations.

\begin{figure}[t]
\begin{subfigure}{1.0\linewidth}
\centering
\includegraphics[width=1.0\linewidth]{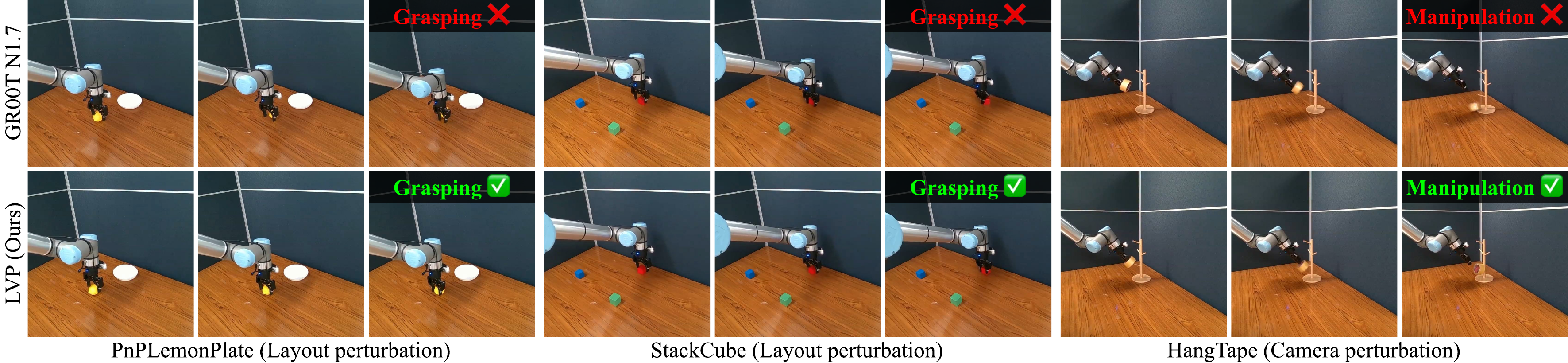}
\caption{Compared to the base policy}
\end{subfigure}

\begin{subfigure}{1.0\linewidth}
\centering
\includegraphics[width=1.0\linewidth]{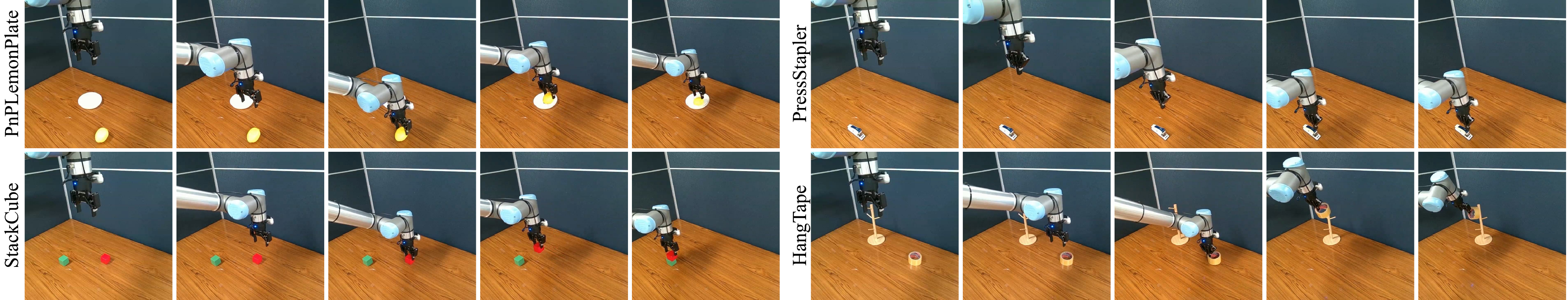}
\caption{Without perturbation}
\end{subfigure}

\begin{subfigure}{1.0\linewidth}
\centering
\includegraphics[width=1.0\linewidth]{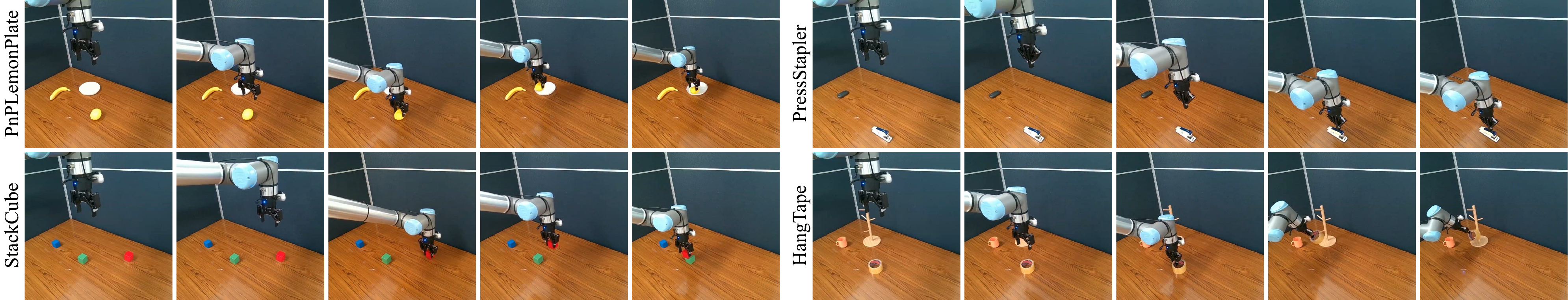}
\caption{Layout -- Distractor}
\end{subfigure}

\begin{subfigure}{1.0\linewidth}
\centering
\includegraphics[width=1.0\linewidth]{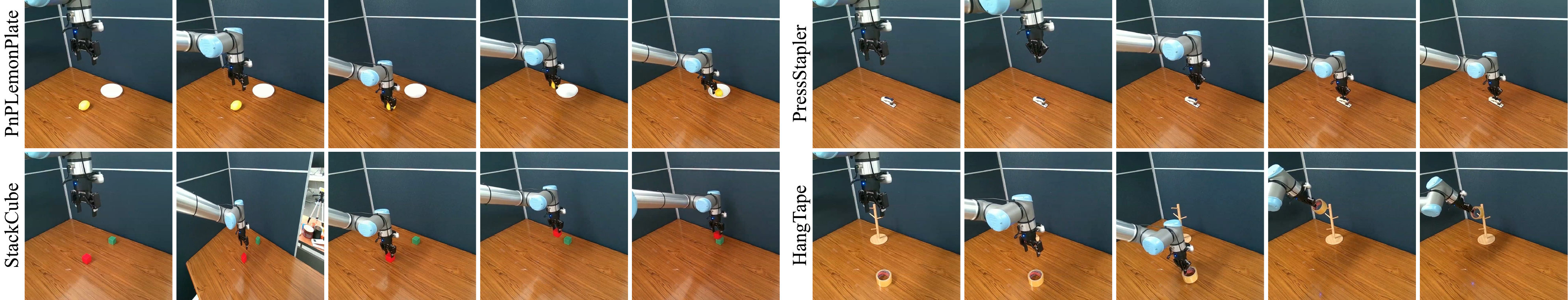}
\caption{Layout -- Target object position}
\end{subfigure}

\begin{subfigure}{1.0\linewidth}
\centering
\includegraphics[width=1.0\linewidth]{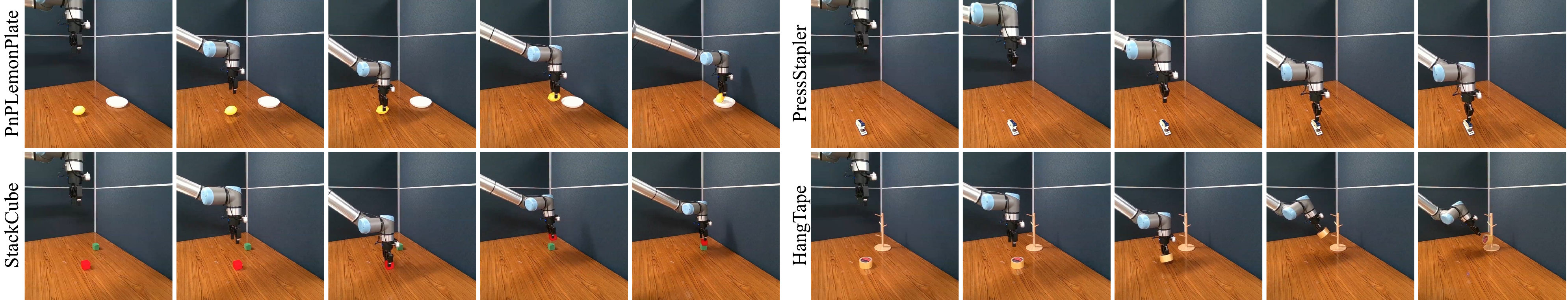}
\caption{Camera -- View1}
\label{subfig:camera1}
\end{subfigure}

\begin{subfigure}{1.0\linewidth}
\centering
\includegraphics[width=1.0\linewidth]{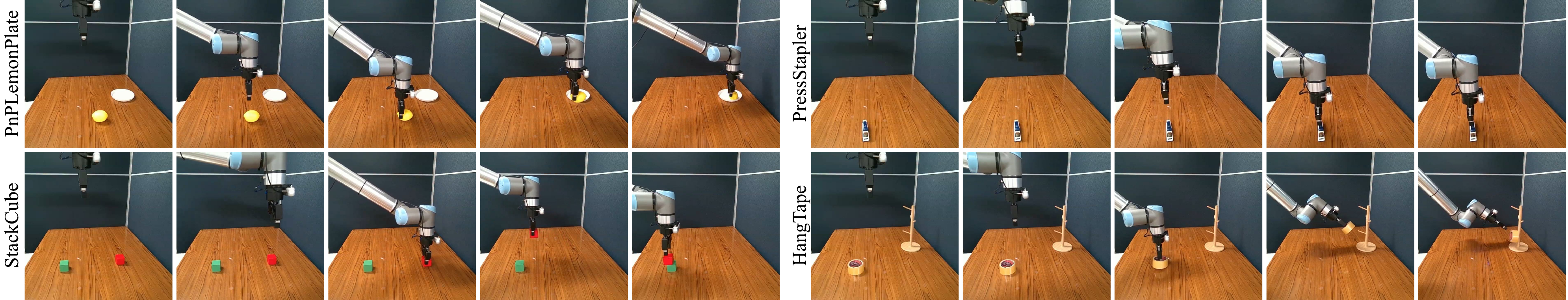}
\caption{Camera -- View2}
\label{subfig:camera2}
\end{subfigure}

\caption{
Qualitative results of LVP using GR00T N1.7 backbone on real-world manipulation tasks.
}
\label{fig:qualitative_appendix}
\end{figure}

\paragraph{Perturbations.}
\begin{table}[t]
\caption{
Success rates (\%) on four real-world manipulation tasks using a UR10e robot.
We evaluate GR00T N1.7 with and without LVP ($N=4, M^\prime=8$) under layout and camera perturbations.
}
\label{tab:real-world-perturb}
\begin{center}
\small
\resizebox{\linewidth}{!}{
\begin{tabular}{llllllll}

\toprule
& & & \multicolumn{4}{c}{Tasks (Success Rate, \%)} & \\
\cmidrule(lr){4-7}
Perturb. & Sub-dimension & Model & PnPLemonPlate & StackCube & PressStapler & HangTape & Average \\
\midrule

Layout & Distractor & GR00T N1.7
& 33.3
& 25.0
& 33.3
& 16.7
& 27.1 \\

& & \textbf{+ LVP}
& \textbf{50.0 (+16.7)}
& \textbf{33.3 (+8.3)}
& \textbf{41.7 (+8.4)}
& \textbf{41.7 (+25.0)}
& \textbf{41.7 (+14.6)} \\

\cmidrule(lr){2-8}

& Tgt. Obj. Position & GR00T N1.7
& 16.7
& 16.7
& 66.7
& 41.7
& 35.4 \\

& & \textbf{+ LVP}
& \textbf{41.7 (+25.0)}
& \textbf{50.0 (+33.3)}
& \textbf{66.7 (+0.0)}
& \textbf{50.0 (+8.3)}
& \textbf{52.1 (+16.7)} \\

\midrule

Camera & View1 & GR00T N1.7
& 16.7
& 16.7
& 75.0
& 0.0
& 27.1 \\

& & \textbf{+ LVP}
& \textbf{33.3 (+16.6)}
& \textbf{16.7 (+0.0)}
& \textbf{83.3 (+8.3)}
& \textbf{25.0 (+25.0)}
& \textbf{39.6 (+12.5)} \\

\cmidrule(lr){2-8}

& View2 & GR00T N1.7
& 16.7
& 0.0
& 50.0
& 0.0
& 16.7 \\

& & \textbf{+ LVP}
& \textbf{33.3 (+16.6)}
& \textbf{8.3 (+8.3)}
& \textbf{50.0 (+0.0)}
& \textbf{16.7 (+16.7)}
& \textbf{27.1 (+10.4)} \\

\bottomrule

\end{tabular}
}
\end{center}
\end{table}
Following~\citep{libero-plus_2025}, we consider two types of perturbations: \textit{Layout} and \textit{Camera}.
For the \textit{Layout} perturbation, we apply the following:
\begin{itemize}
    \item \textbf{Distractor}: Add a distractor object to the scene: a banana for PnPLemonPlate, a blue cube for StackCube, a mouse for PressStapler, and a cup for HangTape.
    \item \textbf{Target Object Position}: Shift the target object diagonally on the tabletop plane by $5\,\mathrm{cm}$ in each horizontal direction.
\end{itemize}
For the \textit{Camera} perturbation, we use two different shifts of the third-person viewpoint, as shown in Fig.~\ref{subfig:camera1} and Fig.~\ref{subfig:camera2}.
For each perturbation setting, we run 12 rollouts across the 12 predefined scene configurations.
Tab.~\ref{tab:real-world-perturb} reports the detailed results for each perturbation.

\section{Qualitative Analysis: VLM Understanding of Visual Prompts}
\label{sec:vlm_analysis}
\begin{figure}[t]
\centering
\includegraphics[width=1.0\linewidth]{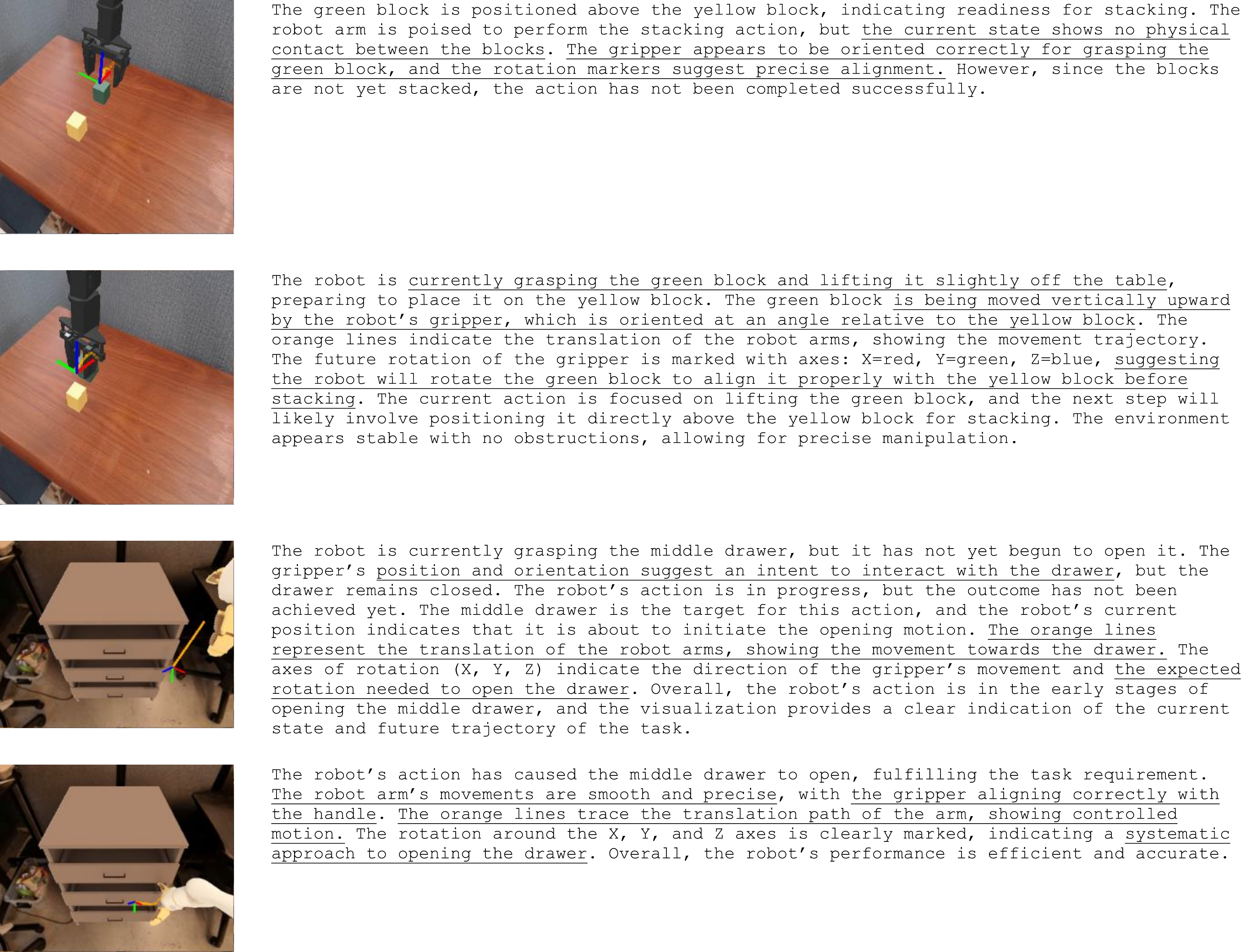}
\caption{
Qualitative textual critiques generated by the VLM given visual prompt overlays.
On the Simpler (WidowX) and Simpler (Google Robot), we generate action candidate using GR00T N1.7~\citep{gr00tn1_2025} and evaluate the visual prompt using Cosmos-Reason2-2B~\citep{cosmos_2025}.
}
\label{fig:vlm_analysis}
\end{figure}

To verify that the underlying Vision-Language Model (VLM) backbone understands the spatial-geometric information embedded in our perspective-aware action projection, we conduct a qualitative evaluation in an open-ended Visual Question Answering (VQA) format.
Specifically, we feed the visually prompted images ($I_i = \Pi(a_i, I)$) to the VLM and prompt it to evaluate the proposed candidate.
The answers of VLM in Fig.~\ref{fig:vlm_analysis} show that the underlying VLM backbone can understand the visual prompts well.

\section{Limitations}
\label{secC:limitations}

While LVP provides significant performance and generalization gains without additional training, it has a few practical limitations:
(1) \textbf{Calibration dependencies:} Perspective-aware projection depends on camera intrinsic and extrinsic parameters ($\mathbf{K}, \mathbf{T}_{\text{robot}}^{\text{camera}}$).
(2) \textbf{VLA model boundedness:} As a test-time sampling method, LVP selects from candidates drawn from the base policy $\pi_\theta$; if the base policy fails to sample any viable trajectory, LVP cannot synthesize a successful plan.
(3) \textbf{Inference latency}: Despite our visual token pruning delivering a $2.26\times$ speedup, evaluating multi-sample visual prompts introduces additional computational latency over single-sample execution.

\newpage


\begin{table}[t]
\caption{
Success rate comparisons (\%) on the LIBERO benchmark using the OpenVLA backbone.
We compare LVP using a full token budget ($M=256$) and our pruned token budget ($M'=16$) across varying numbers of action candidates ($N$).
}
\label{taba1:libero}
\begin{center}
\resizebox{0.7\linewidth}{!}{
\begin{tabular}{lcllllll}
\toprule
& & \multicolumn{4}{c}{Task suites (Success Rate, \%)} & \\
\cmidrule(lr){3-6}
$N$ & Token pruning & Spatial & Object & Goal & Long & Average & Combined Avg. \\
\midrule
 & $\times$ & 84.8 & 89.6 & 77.4 & 59.6 & 77.9 & \\
\multirow{-2}{*}{4} & \checkmark & 85.0 & 88.6 & 81.2 & 58.2 & 78.3 & \multirow{-2}{*}{78.1} \\
\midrule
\rowcolor{blue!10} & $\times$ & 85.0 & 89.4 & 76.6 & 61.2 & 78.1 & \\
\rowcolor{blue!10} \multirow{-2}{*}{8} & \checkmark & 84.8 & 86.6 & 81.0 & 61.0 & 78.4 & \multirow{-2}{*}{\textbf{78.25}} \\
\midrule
 & $\times$ & 87.8 & 89.8 & 78.4 & 62.4 & 79.6 & \\
\multirow{-2}{*}{16} & \checkmark & 85.6 & 86.8 & 78.4 & 56.8 & 76.9 & \multirow{-2}{*}{\textbf{78.25}} \\
\bottomrule
\end{tabular}
}
\end{center}
\end{table}

\begin{table}[t]
\centering
\caption{
We report success rate of LVP using a full token budget ($M=64$) and our pruned token budget ($M'=8$) using GR00T N1.7 backbone across varying numbers of action candidates ($N$).
}
\label{taba2:groot}
\begin{subtable}{\linewidth}
\centering
\caption{
Success rate comparisons (\%) on SimplerEnv (WidowX).
}
\label{taba2:groot-bridge}
\resizebox{0.7\linewidth}{!}{
\begin{tabular}{lcllllll}
\toprule
& & \multicolumn{4}{c}{Tasks (Success Rate, \%)} & \\
\cmidrule(lr){3-6}
$N$ & Token pruning & Spoon & Carrot & Eggplant & Cube & Average & Combined Avg. \\
\midrule
\rowcolor{blue!10} & $\times$ & 81.0 & 68.0 & 54.5 & 36.5 & 60.0 & \\
\rowcolor{blue!10} \multirow{-2}{*}{4} & \checkmark & 83.0 & 66.0 & 47.5 & 37.0 & 58.4 & \multirow{-2}{*}{\textbf{59.2}} \\
\midrule
 & $\times$ & 77.5 & 68.0 & 47.5 & 38.5 & 57.9 & \\
\multirow{-2}{*}{8} & \checkmark & 74.5 & 75.5 & 45.0 & 35.0 & 57.5 & \multirow{-2}{*}{57.7} \\
\midrule
 & $\times$ & 84.0 & 59.0 & 40.5 & 40.5 & 56.0 & \\
\multirow{-2}{*}{16} & \checkmark & 76.5 & 62.5 & 39.0 & 38.0 & 54.0 & \multirow{-2}{*}{55.0}\\
\bottomrule
\end{tabular}
}
\end{subtable}
\vspace{0.5pt}

\begin{subtable}{\linewidth}
\centering
\caption{
Success rate comparisons (\%) on SimplerEnv (Google Robot).
}
\label{taba2:groot-fractal}
\resizebox{0.9\linewidth}{!}{
\begin{tabular}{lclllll}
\toprule
& & \multicolumn{3}{c}{Tasks (Success Rate, \%)} & \\
\cmidrule(lr){3-5}
$N$ & Token pruning & Open drawer & Close drawer & Place in closed drawer & Average & Combined Avg. \\
\midrule
 & $\times$ & 45.5 & 56.0 & 12.5 & 38.0 & \\
\multirow{-2}{*}{4} & \checkmark & 45.0 & 56.5 & 16.5 & 39.3 & \multirow{-2}{*}{38.65} \\
\midrule
 & $\times$ & 40.5 & 55.5 & 16.0 & 37.3 & \\
\multirow{-2}{*}{8} & \checkmark & 45.0 & 58.0 & 18.0 & 40.3 & \multirow{-2}{*}{38.8} \\
\midrule
\rowcolor{blue!10} & $\times$ & 50.0 & 60.5 & 15.0 & 41.8 & \\
\rowcolor{blue!10} \multirow{-2}{*}{16} & \checkmark & 45.0 & 60.0 & 19.0 & 41.3 & \multirow{-2}{*}{\textbf{41.55}} \\
\bottomrule
\end{tabular}
}
\end{subtable}
\end{table}

\begin{table}[t]
\caption{
Success rate (\%) on the perturbed LIBERO-Plus-Long benchmark under seven domain shifts.
We set $M=392, M'=28$ for MolmoAct2 and $M=64, M'=8$ for GR00T N1.7.
}
\label{taba3:libero-plus-long}
\begin{center}
\resizebox{1.0\linewidth}{!}{
\begin{tabular}{llllllllllll}
\toprule
& & & \multicolumn{7}{c}{Perturbations (Success Rate, \%)} & \\
\cmidrule(lr){4-10}
Backbone & $N$ & Token pruning & Layout & Camera & Robot & Language & Light & Background & Noise & Average & Combined Avg. \\
\midrule
\rowcolor{blue!10} \cellcolor{white} & 4 & $\times$ & 68.9 & 46.5 & 61.6 & 80.9 & 80.3 & 81.0 & 69.7 & 68.6 & \\
\rowcolor{blue!10} \cellcolor{white} & 4 & \checkmark& 69.6 & 49.2 & 63.9 & 79.1 & 81.8 & 82.7 & 69.0 & 69.5 & \multirow{-2}{*}{\textbf{69.05}} \\
\cmidrule(lr){2-12}
& 8 & $\times$ & 72.1 & 47.9 & 60.1 & 78.9 & 78.8 & 79.9 & 69.3 & 68.3 & \\
& 8 & \checkmark & 69.9 & 49.4 & 62.1 & 80.2 & 81.0 & 80.3 & 69.3 & 69.1 & \multirow{-2}{*}{68.7} \\
\cmidrule(lr){2-12}
& 16 & $\times$ & 70.2 & 50.8 & 61.3 & 77.0 & 77.7 & 79.2 & 69.5 & 68.4 & \\
\multirow{-6}{*}{\underline{\textit{MolmoAct2}}} & 16 & \checkmark & 70.8 & 47.3 & 63.6 & 82.5 & 81.8 & 78.9 & 70.2 & 69.6 & \multirow{-2}{*}{69.0} \\
\midrule
& 4 & $\times$ & 54.2 & 35.3 & 47.1 & 70.2 & 71.5 & 76.1 & 47.7 & 55.6 & \\
& 4 & \checkmark & 52.9 & 36.0 & 47.6 & 73.4 & 66.1 & 75.4 & 48.1 & 55.5 & \multirow{-2}{*}{55.55} \\
\cmidrule(lr){2-12}
\rowcolor{blue!10} \cellcolor{white} & 8 & $\times$ & 51.9 & 39.9 & 48.9 & 71.0 & 71.5 & 75.1 & 48.1 & 56.5 & \\
\rowcolor{blue!10} \cellcolor{white} & 8 & \checkmark & 57.7 & 37.5 & 46.1 & 72.3 & 67.2 & 74.4 & 51.2 & 56.5 & \multirow{-2}{*}{\textbf{56.5}} \\
\cmidrule(lr){2-12}
& 16 & $\times$ & 52.6 & 32.9 & 46.8 & 70.2 & 67.2 & 73.7 & 49.7 & 54.6 & \\
\multirow{-6}{*}{\underline{\textit{GR00T N1.7}}} & 16 & \checkmark & 51.0 & 37.2 & 43.8 & 71.3 & 69.3 & 75.1 & 52.1 & 55.6 & \multirow{-2}{*}{55.1} \\
\bottomrule
\end{tabular}
}
\end{center}
\end{table}

\newpage

\end{document}